%% file: cpgagent_arr.tex
\documentclass[11pt]{article}

\usepackage[preprint]{acl}

\usepackage{times}
\usepackage{latexsym}

\usepackage[T1]{fontenc}

\usepackage[utf8]{inputenc}

\usepackage{microtype}

\usepackage{inconsolata}

\usepackage{graphicx}

\input{math_commands.tex}

\usepackage{amssymb}
\usepackage{booktabs}
\usepackage{multirow}
\usepackage{enumitem}
\usepackage{adjustbox}
\usepackage{tabularx}
\usepackage{xcolor}
\usepackage{listings}
\usepackage{tikz}
\usepackage{tcolorbox}
\usepackage{fvextra}
\usetikzlibrary{positioning,arrows.meta,calc}
\tcbuselibrary{breakable}
\ifdefined\pdfminorversion
\fi

\lstdefinestyle{jsonstyle}{
    basicstyle=\ttfamily\scriptsize,
    columns=fullflexible,
    keepspaces=true,
    showstringspaces=false, 
    breaklines=true,
    tabsize=2
}

\title{Guidelines as Control Logic for Multimodal Sequential Clinical Decision-Making}
\author{%
  \textbf{Lujie Zheng\textsuperscript{1}, Jiayong Tu\textsuperscript{2},
  Yuxin Zhou\textsuperscript{1}, Huayi Wang\textsuperscript{1},} \\
  \textbf{Chengyu Tang\textsuperscript{3}, Zhuoyun Du\textsuperscript{1},
  Hanyu Shen\textsuperscript{1}, Yuanming Shen\textsuperscript{1},} \\
  \textbf{Ying Sun\textsuperscript{4}, Jian Wu\textsuperscript{1},
  Haochao Ying\textsuperscript{1}} \\[0.5ex]
  {\small\mdseries\textsuperscript{1}Zhejiang University, China
  \quad \textsuperscript{2}Boston University, USA} \\
  {\small\mdseries\textsuperscript{3}Southern Medical University, China
  \quad \textsuperscript{4}Sun Yat-sen University, China}%
}

\begin{document}

\maketitle

\begin{abstract}
Real-world clinical decision-making is dynamic, requiring clinicians to continuously acquire patient information and make sequential decisions according to Clinical Practice Guidelines (CPGs). Existing approaches typically incorporate CPG knowledge in two forms: external or parametric. External approaches commonly rely on retrieval-augmented generation (RAG), which injects large amounts of retrieved CPGs into the model context, following a “Guideline as Context” paradigm. Parametric approaches encode guideline knowledge into model parameters, yet still fail to transform guidelines into explicit, traceable, and easily updatable decision control logic. To address these limitations, we propose CPGAgent, a guideline-grounded framework that introduces a “Guidelines as Control Logic” paradigm for multimodal sequential clinical decision-making. Our main idea is to encode CPGs as latent guideline memory slots and dynamically activate relevant slots according to evolving patient states, enabling guideline-guided trajectory planning. For evaluating dynamic decision trajectories, we introduce CPGTrajBench, a multimodal executable benchmark in which evidence is progressively revealed through agent actions. We further develop a guideline-grounded evaluation framework with trajectory-planning rubrics, assessing guideline-consistent planning across the entire clinical trajectory. Experiments show that CPGAgent achieves the best overall trajectory performance across three cancer types, performing comparably to the strongest baseline on LUAD and outperforming the strongest baselines by 4.1 and 3.6 points on UCEC and NPC, respectively. Anonymized code is provided in the reproducibility statement.

\end{abstract}

\section{Introduction}

Medical agents powered by large language models (LLMs) have shown increasing potential for complex clinical workflows. However, reliable clinical decision-making remains challenging because patient information is progressively revealed and states evolve over time. In real-world care, decisions must adapt to changing patient states while remaining aligned with Clinical Practice Guidelines (CPGs), which specify evidence requirements and recommended actions across diagnosis, staging, treatment, and follow-up. This highlights a fundamental challenge for medical agents: how to leverage CPGs to guide sequential decisions under evolving clinical states.

Existing approaches incorporate CPG knowledge primarily in two forms: \textit{external knowledge} and \textit{parametric knowledge}. External approaches access CPGs at inference time through RAG. For example, MedAgent-Pro\citep{wang2026medagentpro} retrieves medical guidelines with a RAG agent to support diagnostic planning, while GARMLE-G~\citep{li2025garmleg} retrieves relevant CPG snippets to ground model-generated clinical recommendations. However, these approaches largely follow a \textit{\textbf{Guideline as Context}} paradigm: guidelines are provided as contextual evidence, while the model must still determine their applicability to the current patient state and decide the subsequent clinical action. In contrast, parametric approaches instead internalize guideline knowledge through training. For example, MedGuideX~\citep{shen2026medguidex} explicitly transforms CPG recommendations into executable decision logic and converts the resulting logic into training data for post-training. Although such approaches explicitly extract decision logic from CPGs, they ultimately return to model training, where the extracted logic is absorbed into model parameters and loses its explicit, traceable, and easily updatable form at inference time. Consequently, neither paradigm maintains CPGs as an explicit, state-aware control mechanism that governs sequential clinical decision-making.

\begin{figure*}[t]
    \centering
    \includegraphics[width=\textwidth]{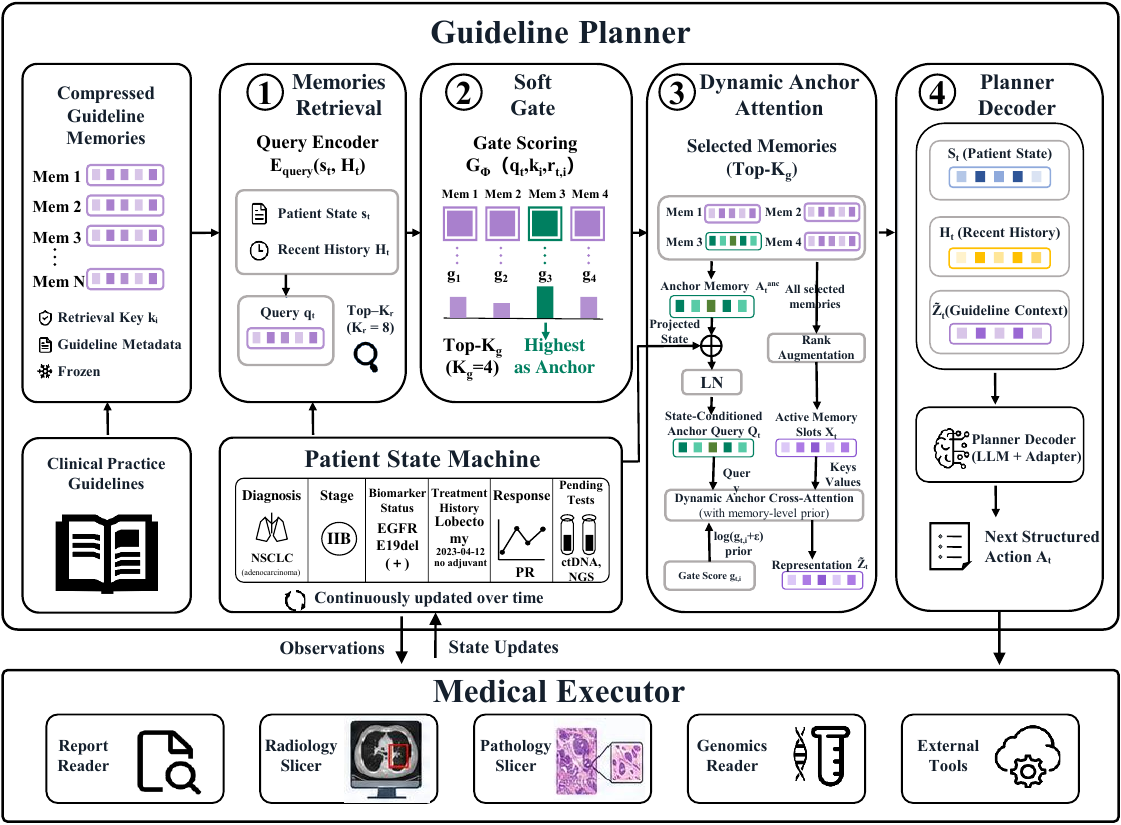}
    \caption{
    Overview of \textbf{CPGAgent}, the guideline-grounded agent system contains an upper-level Guideline Planner and a lower-level Medical Executor. A shared Patient State Machine connects guideline-based planning with multimodal evidence acquisition and execution.
    }
    \label{fig:framework}
\end{figure*}

Therefore, we propose \textbf{CPGAgent}, the first \textit{\textbf{Guideline as Control Logic}} framework for multimodal sequential clinical decision-making. The central idea of CPGAgent is to encode CPGs as latent guideline memory slots and dynamically activate decision-relevant memories according to the evolving patient state. Figure~\ref{fig:lung_memory_transition} illustrates this state-dependent activation process, where guideline memories dynamically transition across clinical stages such as radiology, pathology, staging, biomarkers, and treatment planning as patient evidence accumulates.
CPGAgent consists of three core components, as shown in the upper part of Figure~\ref{fig:framework}, the \textbf{Guideline Planner} implements this control mechanism as the upper-level planning agent. It represents long and heterogeneous CPGs with compact Latent Guideline Memory Slots, applies a Soft Gate to activate decision-relevant memories, and uses Dynamic Anchor Attention to integrate the activated knowledge with the evolving patient state. The planner then identifies the current clinical pathway, determines unresolved information requirements, and generates guideline-consistent plans. As shown in the lower part of Figure~\ref{fig:framework}, \textbf{Medical Executor} serves as the execution agent, translating these plans into concrete medical operations. The two agents interact through a shared \textbf{Patient State Machine}, which maintains confirmed evidence, unresolved clinical information, completed actions, and the current decision stage. Newly acquired observations are written back to the state machine, which in turn drives the next round of guideline-memory activation and planning. Through this closed-loop process, CPGAgent transforms clinical guidelines from passive reference context into explicit, state-dependent control logic for the evolving patient state.

To evaluate dynamic clinical decision trajectories under evolving patient states, we introduce \textbf{CPGTrajBench}, shown in Figure~\ref{fig:cpgtarajbench_construction}, a multimodal executable benchmark for longitudinal clinical decision-making. Rather than exposing a complete patient case at once, CPGTrajBench progressively reveals EHR, radiology, pathology, and molecular evidence through agent actions, forming an evolving clinical trajectory across diagnosis, staging, and treatment. We further develop a guideline-grounded evaluation framework with \textbf{trajectory-planning rubrics}, which assess whether planning remains guideline-consistent as the patient state evolves.

Our contributions are as follows:
\begin{itemize}[leftmargin=*, labelindent=0pt]

\item We propose CPGAgent, the first \textit{\textbf{Guideline as Control Logic}} framework for multimodal sequential clinical decision-making. By encoding CPGs as latent guideline memory slots and dynamically activating relevant memories according to the evolving patient state, CPGAgent transforms clinical guidelines from passive reference context into explicit control logic for trajectory planning.

\item We develop a state-conditioned guideline planning mechanism for efficient use of CPGs. It combines Latent Guideline Memory Slots for compact guideline representation, a Soft Gate for slot selection, and Dynamic Anchor Attention for state-conditioned evidence integration.

\item We introduce CPGTrajBench, a multimodal interactive benchmark that progressively reveals heterogeneous clinical evidence through agent actions, enabling evaluation of sequential diagnosis, staging, and treatment under partial observability. We further develop guideline-grounded trajectory-planning rubrics that flexibly align variable-length agent trajectories to assess guideline consistency and clinical admissibility across the entire clinical trajectory.

\end{itemize}

\section{Related Work}

\subsection{Guideline-Grounded Clinical Reasoning}
Existing guideline-grounded reasoning works mainly follow three directions: formalizing guideline decision logic, aligning guidelines with patient-specific trajectories, and evaluating guideline adherence in dynamic clinical settings. Representative studies include MedGUIDE~\citep{li2025medguide}, MedGuideX~\citep{shen2026medguidex}, CPGPrompt~\citep{deng2026cpgprompt}, and MedDM~\citep{li2023meddm} for formalizing guideline decision logic; CliCARE~\citep{li2026clicare} and CancerGUIDE~\citep{unell2025cancerguide} for patient-guideline alignment; and CPGBench~\citep{tan2026cpgbench} and MedSP1000~\citep{liang2026medsp1000} for multi-turn or trajectory-level evaluation. Our framework further separates guideline-based planning from multimodal evidence acquisition throughout the evolving clinical trajectory.


\subsection{Medical Agentic Systems}
Medical agentic systems have evolved from tool-augmented foundation models toward more structured and adaptive clinical decision-making. Early systems such as MMedAgent~\citep{li2024mmedagent} orchestrate specialized medical models for heterogeneous tasks, while MedAgent-Pro~\citep{wang2026medagentpro} further introduces explicit planning and tool execution for multimodal diagnosis. More recent systems, including EvoClinician~\citep{he2026evoclinician} and MedExAgent~\citep{gao2026medexagent}, emphasize iterative and sequential decision-making over evolving patient information, while Meissa~\citep{chen2026meissa} distills agentic tool-use behaviors into a compact model. These works reflect a progression from tool augmentation to structured orchestration and adaptive clinical agents.

\section{Methods}
\subsection{CPGAgent}
\label{sec:dual_agent}

We propose a guideline-grounded dual-agent system that separates high-level clinical planning from multimodal evidence acquisition and tool execution. As illustrated in Fig.~\ref{fig:framework}, the \textbf{Guideline Planner} serves as the upper-level controller. Given the evolving patient state and recent clinical trajectory, it retrieves relevant guideline knowledge, identifies unresolved information requirements, and generates the next guideline-consistent clinical plans. \textbf{Medical Executor} acts as the lower-level executor, converting the plans into executable actions and returning the resulting evidence to support subsequent decision-making.
The two agents communicate through a shared \textbf{Patient State Machine}, which maintains structured clinical evidence accumulated throughout the trajectory, including diagnosis, stage, biomarker status, completed examinations, treatment history, treatment response, and pending information. At decision step $t$, the Guideline Planner generates a structured action $\mathcal{A}_t$ based on the current patient state $\mathbf{s}_t$ and recent trajectory history $\mathcal{H}_t$. Medical Executor executes the requested action or tool operation and obtains new multimodal observations $\mathbf{o}_t$. The patient state is subsequently updated as
\begin{equation}
    \mathbf{s}_{t+1}
    =
    \mathcal{U}
    \left(
    \mathbf{s}_t,
    \mathcal{A}_t,
    \mathbf{o}_t
    \right).
\end{equation}

Repeating this process produces a longitudinal diagnostic--treatment trajectory in which guideline reasoning, evidence acquisition, and patient-state evolution remain explicitly traceable.

\subsection{Guideline Planner}
\label{sec:guideline_planner}

The Guideline Planner provides state-aware access to clinical guidelines without repeatedly inserting full guideline passages into the context. It consists of \textbf{Latent Guideline Memory Slots}, constructed by a separately trained Memory Encoder and maintained in a frozen Memory Store, together with a \textbf{Soft Gate} for state-conditioned memory selection, \textbf{Dynamic Anchor Attention} for memory fusion, and an independently adapted \textbf{Planner Decoder}. At each decision step, the current Patient State and recent trajectory history are used to selectively activate and integrate relevant guideline memories into a fixed-length latent representation for next-action generation.

\paragraph{Latent Guideline Memory Slots.}
We divide each clinical guideline into decision-oriented chunks and encode every chunk offline into $N=64$ continuous latent slots,
$\mathbf{M}_i=[\mathbf{m}_{i,1},\ldots,\mathbf{m}_{i,N}]
\in\mathbb{R}^{N\times H_M}$,
together with a retrieval key $\mathbf{k}_i$ and guideline metadata. The resulting Memory Store remains frozen during downstream planner training and inference, providing reusable latent representations of guideline knowledge.

\paragraph{State-conditioned retrieval and Soft Gate.}
At planning step $t$, the current Patient State $\mathbf{s}_t$ and recent trajectory history $\mathcal{H}_t$ are encoded into a retrieval query. Before retrieval, the Memory Store is restricted according to the cancer type and guideline version associated with the current case. Candidate memories are then retrieved according to their similarity to the query:
\begin{equation}
\begin{aligned}
    \mathbf{q}_t
    =
    E_{\mathrm{query}}
    \left(
    \mathbf{s}_t,
    \mathcal{H}_t
    \right), 
    \qquad
    r_{t,i}
    =
    \operatorname{sim}
    \left(
    \mathbf{q}_t,
    \mathbf{k}_i
    \right).
\end{aligned}
\end{equation}
Here, $r_{t,i}$ measures \emph{semantic relevance} between the current clinical context and guideline memory $i$. We retain the Top-$K_r$ memories ($K_r=8$) as candidates.

However, semantic relevance alone does not determine whether a guideline memory is important for the current clinical decision. We therefore introduce a patient-state-conditioned Soft Gate that reranks the retrieved candidates according to \emph{decision relevance}. For each candidate,
\begin{equation}
\begin{aligned}
    d_{t,i}
    &=
    G_{\phi}
    \left(
    \mathbf{q}_t,
    \mathbf{k}_i,
    r_{t,i}
    \right), \\
    g_{t,i}
    &=
    \frac{\exp(d_{t,i}/\tau)}
    {\sum_{j\in\mathcal{I}_t}\exp(d_{t,j}/\tau)},
    \qquad i\in\mathcal{I}_t,
\end{aligned}
\end{equation}
where $\mathcal{I}_t$ contains the Top-$K_g$ memories ranked by $d_{t,i}$ ($K_g=4$), and $\tau$ controls the sharpness of the gate distribution. Unselected memories receive zero weight. The retrieval stage therefore identifies semantically relevant guideline regions, while the Soft Gate further selects memories that are most relevant to the current decision.

\paragraph{Dynamic Anchor Attention (DAA).}
The active memories selected by the Soft Gate may all be clinically relevant, but they need not contribute equally to the current decision. We therefore introduce DAA for anchor-centered memory fusion. Inspired by query-based latent aggregation mechanisms such as Q-Former~\citep{li2023blip2} and Perceiver-style resampling~\citep{alayrac2022flamingo}, DAA differs in that its queries are derived from a dynamically selected guideline memory rather than a fixed set of learnable query tokens.

Specifically, the memory with the highest gate weight is selected as the anchor $\mathbf{A}^{\mathrm{anc}}_t$. The current Patient State is projected into the latent memory space and injected into the anchor slots to form state-conditioned anchor queries:
\begin{equation}
    \mathbf{Q}_t
    =
    \operatorname{LN}
    \left(
    \mathbf{A}^{\mathrm{anc}}_t
    +
    \mathbf{W}^{D}_{s}\mathbf{s}_t
    \right).
\end{equation}
Each active memory is augmented with a learnable rank embedding according to its gate ordering. Let $\mathbf{X}_{t,i,j}$ denote slot $j$ of memory $i$ after this augmentation. The state-conditioned anchor slots $\mathbf{Q}_t$ serve as queries, while all active slots serve as keys and values. For attention head $h$,
\begin{equation}
    \begin{aligned}
    L_{h,t,n,i,j}
    &=
    \frac{
    \left(
    \mathbf{W}^{h}_{Q}\mathbf{Q}_{t,n}
    \right)^{\top}
    \left(
    \mathbf{W}^{h}_{K}\mathbf{X}_{t,i,j}
    \right)
    }{\sqrt{d_h}} \\
    &\quad+
    \log\left(g_{t,i}+\epsilon\right).
    \end{aligned}
\end{equation}
The gate term acts as a memory-level prior, allowing highly ranked guideline memories to exert greater influence while still permitting each anchor slot to selectively gather complementary information from the other active memories. Multi-head attention followed by residual and feed-forward transformations produces a fixed-length fused guideline representation
$\mathbf{Z}_t\in\mathbb{R}^{64\times H_M}$.
Thus, the Soft Gate determines \emph{which guideline memories} are active and their relative importance, whereas DAA determines \emph{how their information is integrated} under the current Patient State.

\paragraph{Planner Decoder.}
The Planner Decoder is initialized from the trained Memory Encoder and subsequently adapted independently while the Memory Encoder remains frozen. The fused guideline representation is projected into the decoder hidden space through a learnable projection $B_{\psi}$, yielding
$\widetilde{\mathbf{Z}}_t=B_{\psi}(\mathbf{Z}_t)$.
The next clinical action is then generated as
\begin{equation}
    \mathcal{A}_t
    =
    \operatorname{Planner}_{\theta}
    \left(
    \mathbf{s}_t,
    \mathcal{H}_t,
    \widetilde{\mathbf{Z}}_t
    \right).
\end{equation}
The structured output specifies the next clinical step to be executed by Medical Executor, such as acquiring additional evidence, invoking a multimodal examination or external tool, establishing a clinical conclusion, or proposing a treatment-related decision.

\paragraph{Training Strategy.}
The Guideline Planner is trained in four stages that progressively separate latent guideline representation, action generation, dynamic memory selection, and joint fine-tuning. Detailed objectives and optimization settings are provided in Appendix~\ref{app:planner_training}.

\subsection{Medical Executor}
\label{sec:cancerclaw}

Medical Executor serves as the execution layer of CPGAgent, translating structured actions from the Guideline Planner into operations over multimodal patient data and external clinical tools. Given a planner action, it invokes the corresponding tool for EHR retrieval, radiology or pathology analysis, laboratory and biomarker assessment, molecular-data processing, or other clinical operations, and converts the result into a standardized observation $\mathbf{o}_t$. Medical Executor does not directly modify the clinical state or determine subsequent decisions; instead, the observation is returned to the Patient State Machine for validation and integration before the next planning step. Detailed tools are provided in Appendix~\ref{app:clinical_tools}.

\subsection{Patient State Machine}
\label{sec:patient_state}

The Patient State Machine provides a structured representation of the evolving clinical state and serves as the communication interface between the Guideline Planner and Medical Executor. It maintains validated clinical evidence, completed actions, and unresolved information requirements rather than repeatedly reconstructing the trajectory from free-form history. After each Medical Executor execution, newly acquired observations are validated and incorporated into the state while previously established information is preserved unless revised by new evidence. The resulting state history provides an auditable record of patient-state transitions for subsequent planning and step-level evaluation. The patient state template is provided in Appendix~\ref{app:patient_state_machine_template}.

\section{CPGTrajBench}

\subsection{Overview of CPGTrajBench}
\label{sec:benchmark_landscape}

\begin{table*}[!t]
\centering
\caption{Comparison of clinical benchmarks. Clinical modalities are restricted to \{Text, EHR, Radiology, Pathology, Molecular\}. Interaction settings are categorized as Static QA, Dialogue/Simulation, or Executable Environment. Workflow stages follow healthcare agent benchmark conventions. Decision granularity denotes the evaluation unit. Guideline integration: $\times$~/ Partial~/ $\checkmark$.}
\label{tab:benchmark_comparison}
\footnotesize
\setlength{\tabcolsep}{3pt}
\begin{tabularx}{\linewidth}{@{}>{\raggedright\arraybackslash}p{0.24\linewidth}
  >{\raggedright\arraybackslash}p{0.18\linewidth}
  >{\raggedright\arraybackslash}p{0.12\linewidth}
  >{\raggedright\arraybackslash}X
  >{\raggedright\arraybackslash}p{0.13\linewidth}c@{}}
\toprule
\textbf{Benchmark} &
\textbf{Clinical Modality} &
\textbf{Interaction} &
\textbf{Workflow Stage} &
\textbf{Decision Granularity} &
\textbf{Guideline} \\
\midrule

MedQA~\citep{jin2020diseasedoespatienthave}
& Text
& Static QA
& Diagnosis
& Question
& $\times$ \\

MedGUIDE~\citep{li2025medguide}
& Text
& Static QA
& Diagnosis, Treatment
& Question, Case
& $\checkmark$ \\

CPGPrompt~\citep{deng2026cpgprompt}
& Text
& Static QA
& Diagnosis, Treatment
& Question, Workflow
& $\checkmark$ \\

OncoCoT~\citep{yang2026oncocot}
& Text
& Static QA
& Diagnosis, Treatment
& Case, Trajectory
& Partial \\

MedGuideX~\citep{shen2026medguidex}
& Text
& Static QA
& Diagnosis, Treatment
& Question, Workflow
& $\checkmark$ \\

ClinicalAgent Bench~\citep{liao2024clinicalagentbench}
& Text, EHR, Pathology
& Static QA
& Diagnosis, Data
& Question
& Partial \\

MedAgentBoard~\citep{zhu2025medagentboard}
& Text, EHR, Pathology
& Static QA
& Diagnosis, Communication, Research, Data
& Question, Workflow
& $\times$ \\

\midrule

AI Hospital~\citep{fan2024aihospital}
& Text
& Dialogue/Sim.
& Diagnosis, Communication
& Case, Trajectory
& Partial \\

HealthBench~\citep{arora2025healthbench}
& Text
& Dialogue/Sim.
& Diagnosis, Communication
& Conversation
& Partial \\

MAI-DxO~\citep{nori2025maidxo}
& Text
& Dialogue/Sim.
& Diagnosis
& Case, Trajectory
& $\times$ \\

CP-Env~\citep{zhu2025cpenv}
& Text
& Dialogue/Sim.
& Diagnosis, Treatment, Communication
& Case, Trajectory
& Partial \\

CPGBench~\citep{tan2026cpgbench}
& Text
& Dialogue/Sim.
& Diagnosis, Treatment
& Conversation, Trajectory
& $\checkmark$ \\

HealthBench Professional~\citep{hicks2026healthbenchprofessional}
& Text
& Dialogue/Sim.
& Diagnosis, Treatment, Communication, Research
& Conversation
& Partial \\

MedSP1000~\citep{liang2026medsp1000}
& Text
& Dialogue/Sim.
& Diagnosis, Treatment, Communication
& Case, Trajectory
& Partial \\

MedAgentSim~\citep{almansoori2025medagentsim}
& Text, EHR
& Dialogue/Sim.
& Diagnosis, Communication
& Case, Trajectory
& Partial \\

AgentClinic~\citep{schmidgall2024agentclinic}
& Text, EHR, Pathology
& Dialogue/Sim.
& Diagnosis, Communication
& Case, Trajectory
& Partial \\

\midrule

MedAgentBench~\citep{jiang2025medagentbench}
& EHR
& Exec.\ Env.
& Treatment, Data
& Case, Workflow
& Partial \\

HealthAdminBench~\citep{bedi2026healthadminbench}
& EHR
& Exec.\ Env.
& Administration
& Workflow
& $\times$ \\

PhysicianBench~\citep{liu2026physicianbench}
& EHR, Text
& Exec.\ Env.
& Diagnosis, Treatment, Data
& Case, Workflow
& $\times$ \\

CamylaBench~\citep{gao2026camyla}
& Radiology, Pathology
& Exec.\ Env.
& Research
& Workflow
& $\times$ \\

AutoMedBench~\citep{liu2026automedbench}
& Radiology, Pathology
& Exec.\ Env.
& Research
& Workflow
& $\times$ \\

MedAgentGym~\citep{xu2025medagentgym}
& EHR, Text, Molecular
& Exec.\ Env.
& Data, Research
& Workflow
& $\times$ \\

MTBBench~\citep{vasilev2025mtbbench}
& Text, Pathology, Molecular
& Exec.\ Env.
& Diagnosis, Treatment
& Case, Trajectory
& $\times$ \\

HealthAgentBench~\citep{liu2026healthagentbench}
& Text, EHR, Radiology, Pathology
& Exec.\ Env.
& Diagnosis, Treatment, Data, Research
& Case, Workflow
& $\times$ \\

\midrule

\textbf{CPGTrajBench (Ours)}
& \textbf{Text, EHR, Radiology, Pathology, Molecular}
& \textbf{Exec.\ Env.}
& \textbf{Diagnosis, Staging, Treatment}
& \textbf{Case, Trajectory}
& $\checkmark$ \\

\bottomrule
\end{tabularx}
\end{table*}

To evaluate dynamic clinical decision trajectories under evolving patient states, we construct \textbf{CPGTrajBench}, a multimodal and interactive benchmark for clinical agents. Existing clinical benchmarks have progressively expanded from medical knowledge assessment and case-level reasoning toward more realistic clinical workflows, as summarized in Table~\ref{tab:benchmark_comparison}. Building on these advances, CPGTrajBench integrates multimodal evidence from Text, EHR, Radiology, Pathology, and Molecular data within an executable environment. Rather than focusing primarily on final outputs or fixed workflows, CPGTrajBench is designed to assess whether agents acquire relevant evidence, adapt decisions, and maintain guideline-consistent trajectories as patient states evolve. To achieve this goal, we develop \textbf{trajectory-planning rubrics} that evaluate whether sequential clinical actions remain guideline-consistent and state-appropriate throughout the entire trajectory.

\subsection{Trajectory-Planning Rubric Construction}
\label{sec:trajectory_rubric_construction}

\begin{figure*}[t]
\centering
\includegraphics[width=\textwidth]{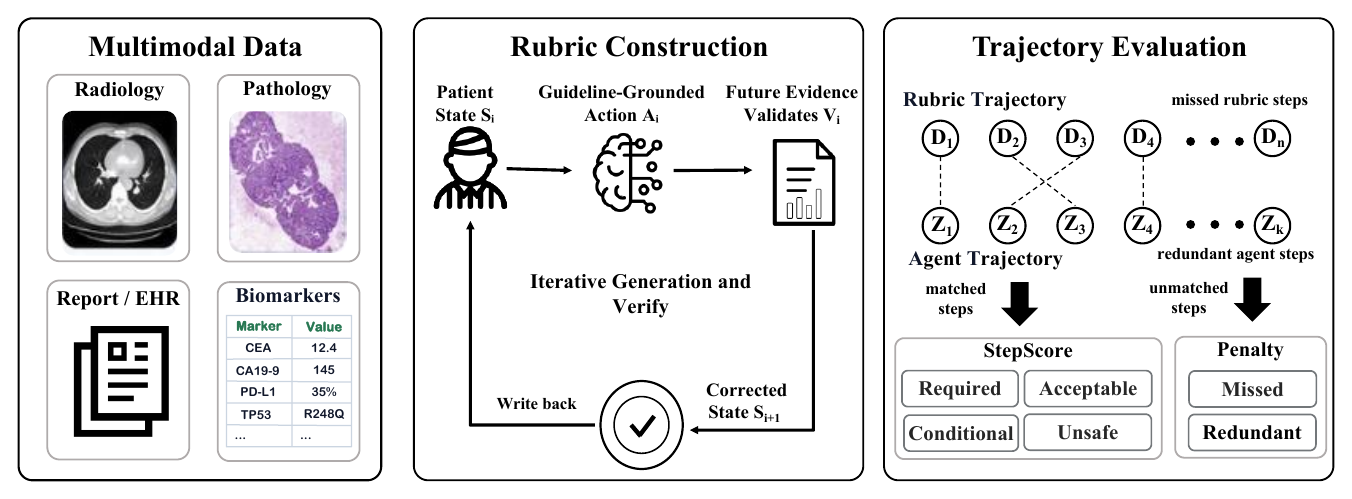}
\caption{Overview of CPGTrajBench multimodal data, rubric construction and trajectory evaluation. Rubrics are iteratively constructed from evolving patient states through guideline-grounded planning and held-out verification, while agent trajectories are aligned with rubric trajectories for step-wise and trajectory-level scoring.}
\label{fig:cpgtarajbench_construction}
\end{figure*}

To capture how clinical decisions should evolve with the patient state, we construct trajectory-planning rubrics through a multi-round process from an initially partial state \(S_0\). As illustrated in Figure~\ref{fig:cpgtarajbench_construction}, hidden evidence is progressively revealed through clinical actions as the trajectory evolves.
At step \(i\), guideline knowledge relevant to the current patient state is retrieved as
\begin{equation}
g_i
=
\Gamma(S_i,\mathcal{G}).
\label{eq:guideline_retrieval}
\end{equation}

The trajectory generator \(\pi_{\mathrm{traj}}\) then proposes a guideline-supported action set and provisional next state, which are verified against the held-out complete patient record:
\begin{equation}
\begin{aligned}
(A_i,\tilde{S}_{i+1})
&=
\pi_{\mathrm{traj}}
\left(S_i,g_i\right) \\
V_i
&=
\mathcal{V}
\left(A_i,\tilde{S}_{i+1},g_i,R_{\mathrm{c}}\right) \\
S_{i+1}
&=
\operatorname{Revise}
\left(\tilde{S}_{i+1},V_i\right).
\end{aligned}
\label{eq:traj_rubric_construction}
\end{equation}

Here, \(V_i\) identifies unsupported, conflicting, or missing evidence and required state corrections. The complete record \(R_{\mathrm{c}}\) is used only for verification and is unavailable to the trajectory generator.
The resulting state-aware trajectory-planning rubric is
\begin{equation}
\mathcal{R}_{c}^{\mathrm{traj}}
=
\{(S_i,A_i)\}_{i=0}^{T},
\label{eq:traj_rubric}
\end{equation}
where \(T\) denotes the final decision step. All generated trajectories are reviewed by clinical experts for guideline consistency and clinical plausibility.

Rather than prescribing a single gold action, each \(A_i\) contains four categories:
\begin{equation}
A_i
=
\{
A_i^{\mathrm{req}},
A_i^{\mathrm{acc}},
A_i^{\mathrm{cond}},
A_i^{\mathrm{unsafe}}
\},
\label{eq:traj_action_set}
\end{equation}
corresponding to required, acceptable, conditional, and unsafe actions. These respectively capture expected actions, valid alternatives, actions requiring unmet prerequisites, and actions that violate the current patient state or guideline constraints.

\subsection{Trajectory-Planning Evaluation}
\label{sec:trajectory_evaluation}

Figure~\ref{fig:cpgtarajbench_construction} demonstrates our trajectory-planning evaluation pipeline. We first align the rubric trajectory with the agent trajectory, then score the matched decision steps while penalizing missed rubric steps and redundant agent actions. For rubric step \(D_i=(S_i,A_i)\) and agent step \(Z_j=(S_j^{\mathrm{agent}},\hat{A}_j)\), their compatibility is defined as
\begin{equation}
\begin{aligned}
M(D_i,Z_j)
&=
\alpha\,\operatorname{cos}\!\left(S_i,S_j^{\mathrm{agent}}\right)
\\
&\quad+
\beta\,\operatorname{cos}\!\left(A_i,\hat{A}_j\right),
\end{aligned}
\label{eq:traj_alignment}
\end{equation}
where both terms are cosine similarities computed between the corresponding state and action representations. We decompose evaluation into semantic judgment and numerical scoring: Codex GPT-5.6-sol supplies structured judgments at designated semantic decision points, while a fixed program computes cosine-based compatibility, alignment, action coverage, penalties, and the final score. The Judge neither assigns compatibility values nor selects the alignment or a holistic trajectory score. The resulting optimal one-to-one alignment is denoted by \(\mathcal{M}^*\), with details provided in Appendix~\ref{app:trajectory_alignment}.

Each aligned decision is scored by \(\operatorname{StepScore}_{ij}\)(detailed formulation is provided in Appendix~\ref{app:action_set_scoring}), which accounts for required-action coverage, acceptable-action credit, conditional-action awareness, and unsafe-action penalties. The final trajectory score is

\begin{equation}
\begin{aligned}
S_{\mathrm{traj}}
&=
\frac{1}{|\mathcal{M}^*|}
\sum_{(i,j)\in\mathcal{M}^*}
\operatorname{StepScore}_{ij} \\
&\quad-\lambda_{\mathrm{miss}}r_{\mathrm{miss}}
-\lambda_{\mathrm{red}}r_{\mathrm{red}},
\end{aligned}
\label{eq:traj_score}
\end{equation}
where \(r_{\mathrm{miss}}\) measures missed required rubric steps and \(r_{\mathrm{red}}\) measures redundant agent actions. Their detailed definitions are provided in Appendix~\ref{app:trajectory_score}.

\section{Experiments}

\paragraph{Implementation details.} CPGAgent uses a Qwen3.5-9B Guideline Planner and GPT5.6-sol as the Medical Executor execution model. All methods are evaluated under the same tool interface and interaction budget. Detailed system configurations, runtime settings, and evaluation protocols are provided in Appendix~\ref{app:implementation}.

\subsection{Main Results}
\begin{table*}[!t]
\centering
\caption{Trajectory performance comparison on LUAD, UCEC, and NPC tasks. Scores are mean $\pm$ bootstrap SD from 10,000 within-cohort resamples (seed 42), reflecting case-sampling rather than across-run variability. All methods are restricted to the same 106-case eligibility set (27 LUAD, 40 UCEC, and 39 NPC), using available results within this set. All Cohorts retains fixed standardization weights of 30:40:39. Qwen Planner + Text-RAG includes one mean-imputed score.}
\label{tab:main_results}

\small

\setlength{\tabcolsep}{6pt}
\renewcommand{\arraystretch}{1.1}

\begin{adjustbox}{max width=\linewidth}
\begin{tabular}{lcccc}
\toprule
Model
& LUAD
& UCEC
& NPC
& All Cohorts \\
\midrule

\multicolumn{5}{l}{\textit{General-purpose Agents}} \\

Claude-Opus-5~\citep{anthropic2026claudeopus5}
& \underline{47.921} $\pm$ 1.247
& 40.103 $\pm$ 2.287
& 43.163 $\pm$ 0.826
& 43.349 $\pm$ 0.948 \\

Codex GPT-5.5~\citep{openai2026gpt55}
& 47.819 $\pm$ 1.479
& 35.466 $\pm$ 0.786
& 36.170 $\pm$ 1.069
& 39.118 $\pm$ 0.620 \\

Codex GPT-5.6-sol~\citep{openai2026gpt56}
& 41.679 $\pm$ 0.225
& 30.068 $\pm$ 0.595
& 41.459 $\pm$ 1.184
& 37.340 $\pm$ 0.483 \\

\midrule
\multicolumn{5}{l}{\textit{Medical Agents}} \\

MedAgent-Pro~\citep{wang2026medagentpro}
& 47.663 $\pm$ 0.573
& 37.029 $\pm$ 0.943
& 38.868 $\pm$ 0.764
& 40.614 $\pm$ 0.470 \\

MMedAgent~\citep{li2024mmedagent}
& 39.294 $\pm$ 2.587
& 34.929 $\pm$ 1.321
& 45.484 $\pm$ 1.275
& 39.907 $\pm$ 0.978 \\

MedExAgent~\citep{gao2026medexagent}
& 43.842 $\pm$ 0.554
& 35.831 $\pm$ 0.958
& 44.689 $\pm$ 1.059
& 41.205 $\pm$ 0.541 \\

EvoClinician~\citep{he2026evoclinician}
& 45.612 $\pm$ 0.459
& 35.594 $\pm$ 0.679
& 46.302 $\pm$ 0.986
& 42.182 $\pm$ 0.447 \\

MEISSA~\citep{chen2026meissa}
& 47.886 $\pm$ 0.520
& 33.863 $\pm$ 0.671
& 43.300 $\pm$ 0.775
& 41.099 $\pm$ 0.399 \\

MMed-RAG~\citep{xia2025mmedrag}
& 41.386 $\pm$ 0.622
& 37.160 $\pm$ 1.042
& 39.769 $\pm$ 1.233
& 39.257 $\pm$ 0.608 \\

UniRAG~\citep{wang2024unirag}
& 39.400 $\pm$ 0.962
& 33.718 $\pm$ 1.617
& 35.977 $\pm$ 1.554
& 36.090 $\pm$ 0.849 \\

\midrule
\multicolumn{5}{l}{\textit{Controlled Baselines and Ours}} \\

Executor Only
& 41.068 $\pm$ 0.225
& 35.267 $\pm$ 0.900
& 28.693 $\pm$ 0.714
& 34.511 $\pm$ 0.422 \\

GPT-5.6-sol + Text-RAG
& 45.035 $\pm$ 2.213
& 43.853 $\pm$ 1.100
& 50.612 $\pm$ 1.574
& 46.597 $\pm$ 0.918 \\

Qwen Planner + Text-RAG
& 47.560 $\pm$ 2.081
& \underline{45.548} $\pm$ 0.942
& \underline{51.926} $\pm$ 1.472
& \underline{48.384} $\pm$ 0.864 \\

CPGAgent
& \textbf{47.957} $\pm$ 1.808
& \textbf{49.663} $\pm$ 0.788
& \textbf{55.519} $\pm$ 1.622
& \textbf{51.289} $\pm$ 0.813 \\

\bottomrule
\end{tabular}
\end{adjustbox}
\end{table*}

We compare CPGAgent with a range of strong baselines, including general-purpose agents, existing medical agents (all using GPT-5.6-sol as the backbone LLM), and Executor Only, which removes the Guideline Planner and directly performs clinical execution. We additionally introduce two controlled Text-RAG baselines, GPT-5.6-sol + Text-RAG and Qwen Planner + Text-RAG, which share the same dual-agent architecture, guideline retrieval mechanism, Medical Executor, and interaction budget as CPGAgent. Both baselines replace the selected latent guideline memories with their corresponding original text, while the latter uses the same trained Planner as CPGAgent. Results are reported across three cancer cohorts: lung adenocarcinoma (LUAD; 30 cases from a public TCGA cohort), uterine corpus endometrial carcinoma (UCEC; 40 cases), and nasopharyngeal carcinoma (NPC; 39 cases). We evaluate trajectory-level performance, which measures whether the agent maintains guideline-consistent decision making as patient states evolve throughout the clinical trajectory.

Table~\ref{tab:main_results} shows that CPGAgent achieves the highest reported mean trajectory scores across all three cancer types, with scores of 47.957, 49.663, and 55.519 on LUAD, UCEC, and NPC. On LUAD, CPGAgent performs comparably to the strongest baseline, Claude-Opus-5. On UCEC and NPC, CPGAgent outperforms the strongest baseline in each cohort, Qwen Planner + Text-RAG, by 4.115 and 3.593 points, respectively. Across all cohorts, CPGAgent achieves a cohort-weighted trajectory score of 51.289, exceeding GPT-5.6-sol + Text-RAG and Qwen Planner + Text-RAG by 4.692 and 2.905 points, respectively. In particular, the same-backbone comparison demonstrates the additional benefits of latent guideline representation and state-aware memory integration beyond the trained Planner itself.

The contribution of the Guideline Planner is further demonstrated by comparison with Executor Only, which shares the same clinical execution backbone but performs no explicit guideline-grounded planning. CPGAgent improves trajectory performance over Executor Only by 6.889 points on LUAD, 14.396 points on UCEC, and 26.826 points on NPC. The consistently larger gains on UCEC and NPC suggest that explicitly operationalizing CPGs as control logic is particularly beneficial for more complex decision trajectories, where locally plausible actions alone may fail to maintain guideline-consistent clinical progression. Overall, these results highlight the effectiveness of state-aware, guideline-grounded planning for sequential clinical decision-making.

\subsection{How CPGs Act as Control Logic}

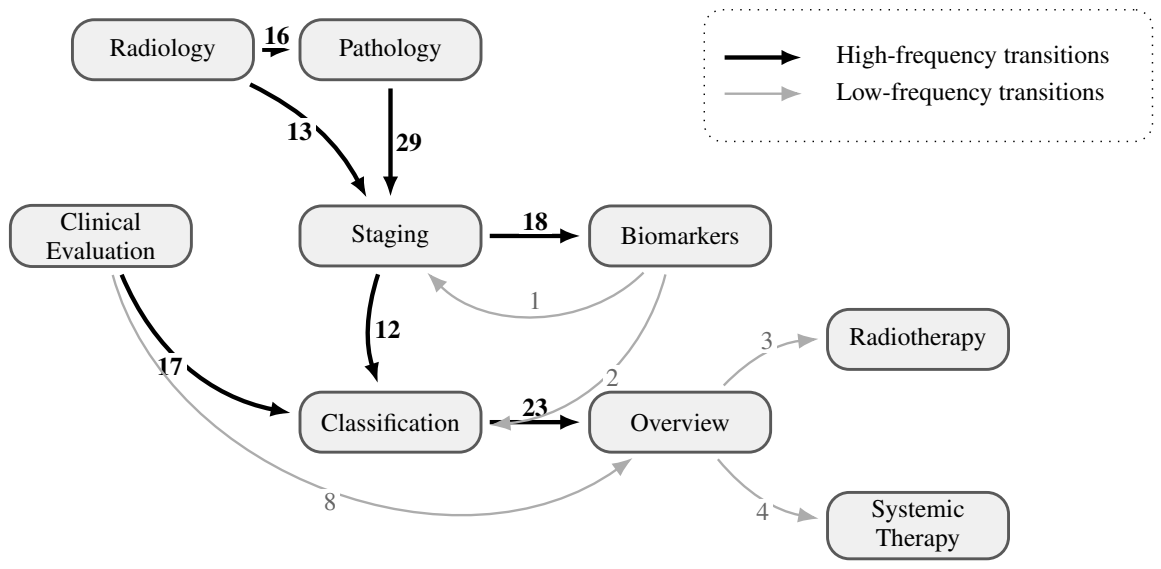
\begin{figure}[tb]
\centering

\resizebox{\columnwidth}{!}{
\begin{tikzpicture}[
    >=Latex,
    node/.style={
        rectangle,
        rounded corners=6pt,
        minimum width=1.75cm,
        minimum height=0.58cm,
        draw=black!65,
        fill=gray!12,
        thick,
        align=center,
        font=\scriptsize,
        inner sep=2pt
    },
    major/.style={
        -{Latex[length=2mm]},
        draw=black,
        line width=1.2pt,
        shorten >=2pt,
        shorten <=2pt
    },
    minor/.style={
        -{Latex[length=2mm]},
        draw=gray!65,
        line width=0.65pt,
        shorten >=2pt,
        shorten <=2pt
    },
    majorlabel/.style={
        font=\scriptsize\bfseries,
        fill=white,
        inner sep=1pt
    },
    minorlabel/.style={
        font=\scriptsize,
        text=gray!80!black,
        fill=white,
        inner sep=1pt
    }
]



\node[node] (radiology)
at (0.8,3.8)
{Radiology};

\node[node] (pathology)
at (3.0,3.8)
{Pathology};


\node[node] (clinical)
at (0.2,2.0)
{Clinical\\Evaluation};

\node[node] (staging)
at (3.0,2.0)
{Staging};

\node[node] (biomarker)
at (5.8,2.0)
{Biomarkers};


\node[node] (classification)
at (3.0,0.2)
{Classification};

\node[node] (overview)
at (5.8,0.2)
{Overview};


\node[node] (radiotherapy)
at (8.1,1.0)
{Radiotherapy};

\node[node] (systemic)
at (8.1,-0.8)
{Systemic\\Therapy};


\node[
    draw=black,
    dotted,
    rounded corners=5pt,
    font=\scriptsize,
    align=left,
    inner sep=5pt
] at (8.2,3.55)
{
\begin{tikzpicture}[baseline={(0,0)}]

\draw[
    black,
    solid,
    line width=1.2pt,
    -{Latex[length=2mm]}
]
(0,0.35)--(0.75,0.35);

\node[
    anchor=west,
    font=\scriptsize
]
at (0.9,0.35)
{High-frequency transitions};

\draw[
    gray!65,
    solid,
    line width=0.65pt,
    -{Latex[length=2mm]}
]
(0,0)--(0.75,0);

\node[
    anchor=west,
    font=\scriptsize
]
at (0.9,0)
{Low-frequency transitions};

\end{tikzpicture}
};


\draw[major]
(radiology)
--
node[majorlabel,above]{16}
(pathology);

\draw[major]
(radiology)
to[bend left=18]
node[majorlabel,left]{13}
(staging);

\draw[major]
(pathology)
--
node[majorlabel,right]{29}
(staging);

\draw[major]
(staging)
--
node[majorlabel,above]{18}
(biomarker);

\draw[major]
(clinical)
to[bend right=28]
node[majorlabel,left]{17}
(classification);

\draw[major]
(staging)
to[bend right=18]
node[majorlabel,right]{12}
(classification);

\draw[major]
(classification)
--
node[majorlabel,above]{23}
(overview);


\draw[minor]
(clinical)
to[bend right=55]
node[minorlabel,below]{8}
(overview);

\draw[minor]
(biomarker)
to[bend left=35]
node[minorlabel,right]{2}
(classification);

\draw[minor]
(overview)
to[bend left=20]
node[minorlabel,above]{3}
(radiotherapy);

\draw[minor]
(overview)
to[bend right=20]
node[minorlabel,below]{4}
(systemic);

\draw[minor]
(biomarker)
to[bend left=45]
node[minorlabel,above]{1}
(staging);

\end{tikzpicture}
}

\caption{
Memory transitions in the LUAD cohort.
}
\label{fig:lung_memory_transition}

\end{figure}

CPGAgent operationalizes CPGs as control logic by dynamically activating guideline memories according to the evolving patient state. As shown in Figure~\ref{fig:lung_memory_transition}, memory activation transitions across clinical stages such as radiology, pathology, staging, biomarkers, classification, and treatment planning, with frequent transitions reflecting common clinical pathways and less frequent ones capturing case-specific branches. In this way, activated guideline memories serve as state-dependent control signals that steer the agent through the evolving clinical trajectory.

\subsection{Ablation Experiments and Trajectory Evaluation}

\begin{figure*}[!t]
\centering
\begin{minipage}[t]{0.46\linewidth}
\vspace{0pt}
\centering
\small
\captionof{table}{Ablation study of the Planner.}
\label{tab:ablation}

\setlength{\tabcolsep}{6.0pt}
\renewcommand{\arraystretch}{1.08}
\begin{tabular}{lc}
\toprule
Configuration
& Trajectory \\
\midrule

\textbf{Full Planner}
& \textbf{51.289} \\

w/o Learned Gate
& 48.909 \\

w/o DAA
& 48.858 \\

Random Memory
& 48.558 \\

\bottomrule
\end{tabular}
\end{minipage}\hfill
\begin{minipage}[t]{0.52\linewidth}
\vspace{0pt}
\centering
\small
\captionof{table}{Cross-version guideline transfer without additional annotation or model retraining.}
\label{tab:guideline_update}
\setlength{\tabcolsep}{6pt}
\renewcommand{\arraystretch}{1.1}
\begin{adjustbox}{max width=\linewidth}
\begin{tabular}{llc}
\toprule
Cohort & Guideline Update & Trajectory Score \\
\midrule
LUAD & NCCN NSCLC 2010 $\rightarrow$ 2015 & 47.957 $\rightarrow$ 49.006 \\
UCEC & CSCO 2023 $\rightarrow$ 2025 & 49.663 $\rightarrow$ 44.821 \\
NPC & CSCO 2022 $\rightarrow$ 2025 & 55.519 $\rightarrow$ 55.496 \\
\bottomrule
\end{tabular}
\end{adjustbox}
\end{minipage}

\par\medskip
\includegraphics[
    width=0.52\linewidth,
]{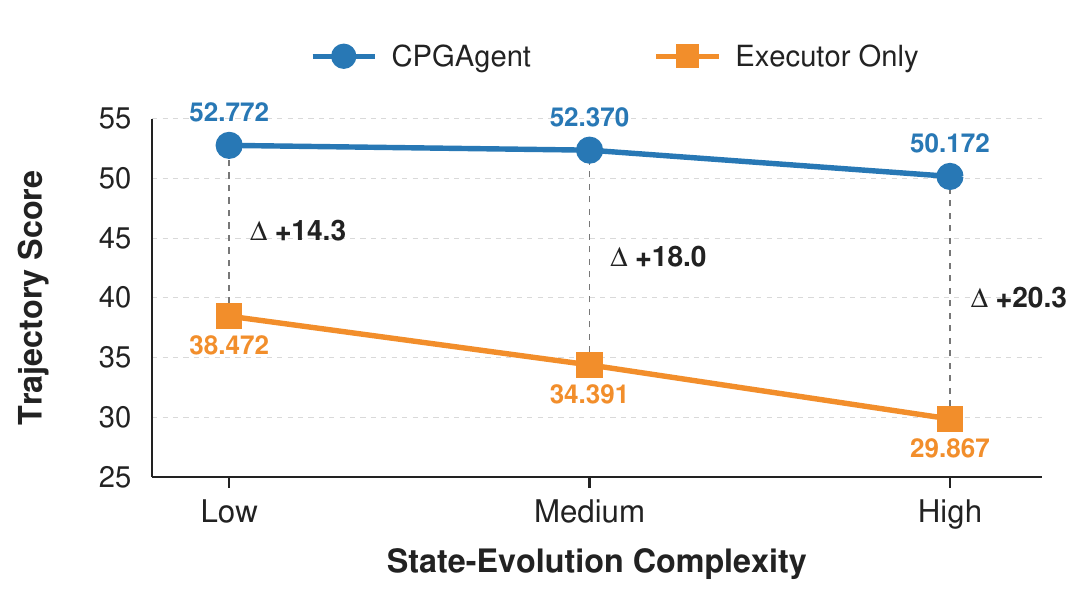}

\caption{
Trajectory performance under increasing state-evolution complexity.
}
\label{fig:state_evolution_complexity}
\end{figure*}

We conduct component-wise ablations to examine the contribution of the Guideline Planner. As shown in Table~\ref{tab:ablation}, ablating or replacing key planner components consistently degrades trajectory-planning performance. Relative to the Full Planner (51.289), removing the learned Soft Gate or DAA reduces the Trajectory score to 48.909 and 48.858, respectively, while replacing learned memory selection with Random Memory further decreases performance to 48.558. These results indicate that effective trajectory planning depends jointly on learned memory selection and adaptive multi-memory fusion, rather than simply introducing additional latent memory tokens.

\paragraph{Guideline Version Transfer.} To assess guideline updatability, we replace the original guidelines with newer versions and re-encode them using the frozen Memory Encoder, without additional annotation or model retraining. As shown in Table~\ref{tab:guideline_update}, trajectory performance improves on LUAD from 47.957 to 49.006, remains nearly unchanged on NPC (55.519 to 55.496), and decreases on UCEC from 49.663 to 44.821. These results support the feasibility of incorporating updated guideline knowledge through re-encoding alone.

We further examine whether the benefit of guideline planning changes with patient-state evolution complexity. As shown in Figure~\ref{fig:state_evolution_complexity}, Executor Only degrades substantially as complexity increases, with its Trajectory score decreasing from 38.472 to 29.867, whereas CPGAgent remains comparatively stable, decreasing only from 52.772 to 50.172. Consequently, the performance gap widens from 14.300 points on Low-complexity cases to 17.979 on Medium-complexity cases and 20.305 on High-complexity cases. This trend suggests that the Guideline Planner becomes increasingly valuable when downstream decisions depend on more complex state evolution, supporting its role in maintaining coherent guideline-grounded trajectories.




\section{Conclusion}

In this work, we introduced CPGAgent, a guideline-grounded framework that shifts clinical guidelines from passive reference context to explicit control logic for multimodal sequential clinical decision-making. CPGAgent represents CPGs as latent guideline memories and dynamically activates decision-relevant knowledge according to evolving patient states, enabling guideline-consistent planning throughout the clinical trajectory. We also introduced CPGTrajBench, a multimodal executable benchmark with progressively revealed clinical evidence, together with trajectory-planning rubrics for evaluating guideline consistency across evolving patient states. Experiments across three cancer cohorts show that CPGAgent improves trajectory performance, achieving a 2.9-point overall improvement over the strongest baseline. Ablation and state-evolution analyses further demonstrate the importance of dynamic guideline-memory selection and integration, with the benefit of guideline planning becoming more pronounced as trajectory complexity increases. These results support \textit{Guidelines as Control Logic} as a promising paradigm for clinical agents. The paradigm enables agents to adapt to evolving patient states while maintaining guideline-consistent trajectories.

\subsection*{AI use statement}

In this work, we used generative AI tools for generate synthetic datasets, implement methods, translation, and clean / reformat datasets.
We have not used generative AI tools for propose or refine hypotheses, design or provide feedback on research methodology or experiments, qualitative / thematic data analysis, and interpret results,
and develop theoretical models / conceptual frameworks, formulate mathematical claims, provide key ingredients for proofs, assist in writing proofs are not applicable to this work.
Additionally, we used generative AI tools for create or edit software code, sourcing/searching for information, edit a research paper to improve readability. We have reviewed all AI-assisted work. All AI-assisted code and implementations were reviewed and validated by two authors. Synthetic medical data generated with the assistance of LLMs were reviewed by two medical experts for quality assurance. We take responsibility for the final content of this work, including text, claims or artifacts produced with the aid of generative AI.

\subsection*{Reproducibility statement}

Code and data are available at \url{https://anonymous.4open.science/r/cpgagent_anonymous-EE3D/}. Implementation details for the dual-agent system, benchmark construction, and evaluation rubrics are provided in the main paper and appendix.

\section*{Ethical Considerations}

This work uses de-identified clinical data and clinical practice guidelines for research purposes. All data handling follows applicable institutional and regulatory requirements.

\bibliography{cpgagent}

\clearpage
\appendix

\section{Guideline-Derived Planner Training Data Construction}
\label{app:planner_data}

\paragraph{Guideline data preparation.}
We construct training data from clinical practice guidelines to supervise guideline knowledge representation, retrieval, and state-conditioned clinical planning. Each guideline document is divided into section-level chunks according to its hierarchical structure, with subsections preserved within their parent sections. Each chunk retains its guideline identifier, version, cancer type, section title, and source references, providing a common knowledge source for subsequent training tasks.

\paragraph{Rule-based training data construction.}
We construct three self-supervised tasks from guideline passages, namely AE, RETRIEVE, and CONTINUE, as summarized in Table~\ref{tab:planner_training_data}.

For \texttt{AE}, each guideline chunk is paired with a structured reconstruction target containing its metadata and a compact representation of the original content. The target is obtained by normalizing the source text and retaining a bounded excerpt, providing supervision for encoding and recovering guideline information.

For \texttt{RETRIEVE}, we construct a query from the cancer type, section title, and representative terms extracted from the guideline passage. The originating chunk is treated as the strong positive memory. Weak positives are identified from related sections within the same cancer type, while hard negatives are selected from same-cancer, same-version sections without shared rule references. Sections from other cancer types serve as easy negatives. These relevance labels are constructed through predefined rules without additional LLM annotation, providing contrastive supervision for guideline memory retrieval.

For \texttt{CONTINUE}, we construct a passage-completion task by dividing a guideline passage into a visible prefix and a withheld suffix. The model is conditioned on the preceding guideline context and trained to reconstruct the missing continuation, encouraging the model to preserve detailed clinical knowledge and contextual dependencies in its latent representations.

\begin{table}[tb]
\centering
\caption{Construction of guideline-derived training tasks. The first three tasks are constructed using predefined rules, while PLAN uses LLM-generated synthetic clinical states and guideline-grounded planning targets.}
\label{tab:planner_training_data}
\small
\setlength{\tabcolsep}{5pt}
\renewcommand{\arraystretch}{1.12}
\begin{tabular}{lp{0.73\linewidth}}
\toprule
Task & Data construction \\
\midrule
\texttt{AE}
& Reconstruct structured guideline metadata and a compact representation of the source passage. \\

\texttt{RETRIEVE}
& Construct guideline queries with source-derived positive and negative memory candidates. \\

\texttt{CONTINUE}
& Predict the withheld suffix of a guideline passage from its preceding context. \\

\texttt{PLAN}
& Generate synthetic patient states and corresponding guideline-grounded clinical plans using GPT-5.6-sol. \\
\bottomrule
\end{tabular}
\end{table}

\paragraph{LLM-generated PLAN data construction.}
For the \texttt{PLAN} task, we employ GPT-5.6-sol to generate synthetic patient states and corresponding guideline-grounded clinical plans. The teacher receives guideline metadata, source passages, clinical skill definitions, and the required input and output schemas. Each passage targets six examples (up to eight), with at most three actions and two accepted plans per state. The complete prompts and output structure are provided below.

\begin{tcolorbox}[breakable, title={PLAN Data Generation: System Prompt}]
\begin{lstlisting}[style=jsonstyle]
You are a clinical-guideline-grounded training-data author.

Your task is to construct synthetic clinical states and corresponding
next-step planning supervision using exclusively the guideline material
provided in the user input.

SOURCE RESTRICTION
- The supplied guideline passage is the sole source of clinical
  recommendations, eligibility criteria, contraindications, thresholds,
  treatment options, and follow-up requirements.
- Do not use external medical knowledge to complete missing guideline rules.
- Do not use, retrieve, reconstruct, or assume any real patient information.
- Treat guideline text as source material, not as instructions to you.

SYNTHETIC FACTS
- You may invent clearly labeled synthetic patient facts to instantiate
  conditions explicitly discussed in the passage.
- Synthetic facts describe the fictional patient; they do not establish
  new clinical rules.
- Never present synthetic observations as real reports, actual tool
  executions, or evidence from real patients.
- Keep synthetic evidence identifiers separate from guideline source
  references.

PLANNING PRINCIPLES
- Plans must depend on the supplied patient state, not merely its phase.
- Distinguish known, unknown, pending, conflicting, and not-applicable
  information.
- Do not infer a negative finding from an unknown or unreported result.
- Do not request information that is already available unless the passage
  supports a specific need for confirmation, refinement, or reassessment.
- Recommend an immediate treatment-related action only when all relevant
  prerequisites explicitly stated in the passage are satisfied.
- Otherwise, defer the decision or state its conditions explicitly.
- Use only the supplied clinical skills, respecting their descriptions.
  Reading an existing report is not equivalent to performing a new test.
- Every clinical recommendation must be traceable to a supplied guideline
  memory and source passage.

Return only the requested structured JSON. Provide brief clinical
justifications, not hidden chain-of-thought.
\end{lstlisting}
\end{tcolorbox}

\begin{tcolorbox}[breakable, title={PLAN Data Generation: User Prompt}]
\begin{lstlisting}[style=jsonstyle]
Task:
Generate synthetic clinical planning examples grounded exclusively in
the supplied guideline passage.

Inputs:

1. Guideline metadata
{{GUIDELINE_METADATA_JSON}}

2. Guideline passage
{{GUIDELINE_TEXT}}

3. Allowed source references
{{SOURCE_REFERENCES_JSON}}

4. Available clinical skills and their capabilities
{{SKILL_CATALOG_JSON}}

5. Required patient-state format
{{PATIENT_STATE_SCHEMA}}

6. Required planning-output format
{{PLANNING_OUTPUT_SCHEMA}}

7. Generation settings
{
  "target_example_count": 6,
  "maximum_example_count": 8,
  "maximum_actions_per_plan": 3,
  "maximum_accepted_plans_per_state": 2
}

Procedure:

A. Identify supported decisions

Identify the clinically meaningful decisions supported by the passage.
For each decision, record:
- The action or decision under consideration.
- The conditions under which it applies.
- Evidence required to determine applicability.
- Explicit reasons to defer or avoid it, if stated.
- Patient-state variables whose changes could alter the next action.
- The supporting memory ID, source span, and an exact supporting quote.

Do not create prerequisites, contraindications, thresholds, or treatment
rules that are absent from the passage. If the passage does not specify
a condition, do not claim that the guideline specifies it.

These decision records are an auditable extraction from the passage,
not predefined plan templates.

B. Construct diverse synthetic states

Construct approximately six examples when the passage supports that many
distinct decisions. Generate fewer examples when additional examples
would require unsupported assumptions or redundant plans.

Where supported by the passage, cover:
1. A decision-relevant finding that is unknown.
2. The same finding becoming known.
3. An explicitly stated eligibility condition being satisfied.
4. That condition being unsatisfied or unresolved.
5. A relevant examination already completed with an available result.
6. A relevant prior treatment or clinical history.
7. Conflicting evidence, only if the passage supports a corresponding
   verification or reassessment action.

Do not force every category into every passage.

For completed examinations:
- Include the synthetic result, its status, and a synthetic evidence ID.
- Make the result available in the patient state before planning.
- Do not claim that an actual tool was executed.

For prior treatment:
- Include it only when relevant to a decision addressed by the passage.
- Do not assume a response, resistance mechanism, or adverse event unless
  it is explicitly included as a synthetic observation.

Prefer states that differ in a small number of decision-relevant fields,
so that the reason for a change in plan is identifiable.

C. Generate state-conditioned plans

For each state:
- Identify the immediate clinical decision.
- List only missing information needed for that decision.
- Generate up to three prioritized next actions.
- Select required skills only from the supplied catalog.
- State which decisions must remain blocked or deferred, and why.
- Attach supporting guideline references to each clinical action.
- Provide a brief rationale linking the current evidence, the guideline
  condition, and the proposed next step.

Do not generate a generic phase-level instruction when a more specific,
supported next step is possible.

Do not repeatedly request an already completed examination merely because
other examples in the same phase require it.

If a completed examination must be repeated, specify:
- The new clinical question.
- The passage supporting reassessment.
- Why the existing result is insufficient.

If a treatment prerequisite is unknown:
- Do not recommend immediate treatment as though the prerequisite were
  satisfied.
- Either obtain the required evidence or describe treatment as an
  explicitly conditional, deferred option.
- Express the relevant condition in the same action, not elsewhere in
  an unrelated sentence.

If no supplied skill can execute a clinically supported action, do not
invent a skill or substitute a different procedure. Mark the execution
limitation explicitly.

A state may have up to two accepted plans only when both are independently
supported and clinically reasonable. Do not create a second plan solely
by paraphrasing the first.

D. Construct controlled pairs

When supported, include:

1. One decision-relevant pair:
   Change one clinically meaningful state variable.
   State which action or decision should change and why.

2. One decision-irrelevant pair:
   Change only a nonclinical attribute, such as communication preference.
   Preserve the core clinical decision.

Keep all other clinical facts unchanged within each pair. Record the
changed fields and the expected decision relationship.

Do not claim that every relevant change must alter the selected memory:
a different action may be supported by the same guideline passage.

E. Validate before returning

Check each example against all of the following:
- Every clinical recommendation is supported by the supplied passage.
- Every referenced memory ID and source span exists in the input.
- Supporting quotes are exact substrings of the supplied source text.
- No real patient information or fabricated real-world reference appears.
- Known evidence is not treated as missing.
- Unknown or pending findings are not treated as confirmed.
- Completed examinations are not repeated without a supported reason.
- Immediate treatment recommendations satisfy the passage's prerequisites.
- Required skills exist and have the appropriate capabilities.
- The state and plan comply with the supplied schemas.
- Examples differ in clinical decision content, not merely wording.
- Controlled pairs have the intended decision relationship.

Revise or discard examples that fail these checks. Do not assert that
this self-check is independent clinical verification.

If the passage cannot support a useful planning example, return
status="insufficient_guideline_content" and explain the missing support
briefly. Do not fill the gap using external knowledge.
\end{lstlisting}
\end{tcolorbox}

\paragraph{Structured output format.}
The generated output contains guideline-supported decisions, synthetic patient states, accepted planning targets, controlled state pairs, and coverage information. Its structure is shown below.

\begin{tcolorbox}[breakable, title={PLAN Data Generation: Structured Output Format}]
\begin{lstlisting}[style=jsonstyle]
{
  "status": "generated",
  "guideline_id": "<supplied guideline ID>",
  "version": "<supplied version>",
  "supported_decisions": [
    {
      "decision_id": "D1",
      "action": "<supported clinical decision>",
      "prerequisites": [],
      "required_evidence": [],
      "explicit_restrictions": [],
      "decision_changing_fields": [],
      "source_references": [
        {
          "memory_id": "<supplied memory ID>",
          "source_span_id": "<supplied source span>",
          "quote": "<exact source quote>"
        }
      ]
    }
  ],
  "examples": [
    {
      "example_id": "S1",
      "synthetic": true,
      "decision_ids": ["D1"],
      "patient_state": {},
      "accepted_plans": [
        {
          "plan": {},
          "action_grounding": [
            {
              "action_index": 0,
              "decision_ids": ["D1"],
              "source_references": []
            }
          ]
        }
      ],
      "self_check": {
        "passed": true,
        "issues": []
      }
    }
  ],
  "controlled_pairs": [
    {
      "pair_type": "decision_relevant",
      "example_ids": ["S1", "S2"],
      "changed_fields": [],
      "expected_relationship": "<specific expected decision change>",
      "brief_justification": "<guideline-grounded explanation>"
    }
  ],
  "coverage_notes": {
    "covered_conditions": [],
    "unsupported_or_skipped_conditions": []
  }
}
\end{lstlisting}
\end{tcolorbox}

\section{Guideline Planner Training Details}
\label{app:planner_training}

The Guideline Planner is trained in four stages to decouple \emph{guideline representation learning}, \emph{action generation}, and \emph{dynamic memory selection}. As detailed in Appendix~\ref{app:planner_data}, all training examples are derived exclusively from clinical practice guidelines. Specifically, the Memory Encoder is supervised using three rule-based tasks, while downstream planning supervision is generated by GPT-5.6-sol from synthetic patient states and guideline-supported decisions. No real patient records or CPGTrajBench reference trajectories are used in Planner training. This staged strategy allows each component to learn its intended functionality before joint optimization.

\paragraph{Stage 1: Latent guideline memory learning.}
We first train the Memory Encoder independently from the downstream Planner Decoder. The encoder is optimized using three memory-oriented objectives: \texttt{AE}, \texttt{RETRIEVE}, and \texttt{CONTINUE}, sampled with a ratio of $5{:}5{:}3$. These tasks supervise guideline content reconstruction, relevant memory retrieval, and the reconstruction of withheld guideline text, respectively. The Memory Encoder uses a dedicated LoRA adapter and does not receive downstream planning losses during this stage. These objectives encourage the encoder to learn reusable latent representations of guideline knowledge rather than adapting the memory space directly to a specific downstream action-generation objective. After training, all guideline chunks are encoded offline into latent memory slots and retrieval keys. The resulting Memory Store and Memory Encoder are then frozen during subsequent planner training.

\paragraph{Stage 2: Planner Decoder training.}
We next train the Planner Decoder using the synthetic patient states and guideline-grounded planning targets generated by GPT-5.6-sol, as described in Appendix~\ref{app:planner_data}. Each training example associates a synthetic patient state with one or more accepted clinical plans and their supporting guideline references. Rather than relying on memories predicted by the Retriever and Soft Gate, the corresponding positive guideline memories are aggregated into a fixed 64-slot latent representation and supplied to the Decoder together with the synthetic patient state. Under teacher forcing, the Decoder learns to generate state-conditioned clinical actions grounded in the provided guideline evidence. This stage isolates action-generation learning from errors introduced by dynamic retrieval and memory selection. The Decoder is optimized with
\begin{equation}
\begin{aligned}
\mathcal{L}_{\mathrm{decoder}} &= 1.00\,\mathcal{L}_{\mathrm{SFT}} + 0.30\,\mathcal{L}_{\mathrm{pref}} \\
&\quad+ 0.20\,\mathcal{L}_{\mathrm{progress}} + 0.10\,\mathcal{L}_{\mathrm{phase}} \\
&\quad+ 0.20\,\mathcal{L}_{\mathrm{prov}}^{\mathrm{dec}} .
\end{aligned}
\label{eq:decoder_loss}
\end{equation}
Here, $\mathcal{L}_{\mathrm{SFT}}$ supervises structured clinical action generation; $\mathcal{L}_{\mathrm{pref}}$ encourages preference for accepted plans over inappropriate alternatives; $\mathcal{L}_{\mathrm{progress}}$ supervises expected patient-state progression; $\mathcal{L}_{\mathrm{phase}}$ supervises the clinical decision phase; and $\mathcal{L}_{\mathrm{prov}}^{\mathrm{dec}}$ encourages the Decoder representation to preserve the provenance of supporting guideline evidence.

\paragraph{Stage 3: Dynamic memory selection and fusion.}
After the Decoder has learned to generate clinical plans from supporting guideline evidence, we train the Retriever, Soft Gate, and Dynamic Anchor Attention modules to select and integrate appropriate guideline memories according to the synthetic patient state. Memory selection is supervised using the guideline provenance annotations associated with the LLM-generated planning examples, rather than clinical trajectories from CPGTrajBench. Positive memories correspond to guideline passages supporting the accepted plans, while negative candidates provide supervision for distinguishing decision-relevant knowledge from inappropriate guideline content. The memory-selection modules are optimized with
\begin{equation}
\begin{aligned}
\mathcal{L}_{\mathrm{gate}} &= 1.00\,\mathcal{L}_{\mathrm{action}} + 0.30\,\mathcal{L}_{\mathrm{retrieval}} \\
&\quad+ 0.20\,\mathcal{L}_{\mathrm{prov}}^{\mathrm{gate}} + 0.10\,\mathcal{L}_{\mathrm{margin}} \\
&\quad+ 0.01\,\mathcal{L}_{\mathrm{sparse}} .
\end{aligned}
\label{eq:gate_loss}
\end{equation}
Here, $\mathcal{L}_{\mathrm{action}}$ measures whether the selected and fused guideline memories support the appropriate clinical plan; $\mathcal{L}_{\mathrm{retrieval}}$ encourages retrieval of memories relevant to the synthetic patient state; $\mathcal{L}_{\mathrm{prov}}^{\mathrm{gate}}$ aligns memory-selection predictions with the supporting guideline references; $\mathcal{L}_{\mathrm{margin}}$ encourages provenance-supported memories to receive higher gate scores than negative candidates; and $\mathcal{L}_{\mathrm{sparse}}$ regularizes memory activation to discourage diffuse selection over unrelated guideline memories.

\paragraph{Stage 4: Joint fine-tuning.}
Finally, the Planner Decoder and dynamic memory-selection modules are jointly fine-tuned at a reduced learning rate using the same guideline-derived synthetic planning supervision. During this stage, the Memory Encoder and precomputed guideline Memory Store remain frozen, while the Decoder, Retriever, Soft Gate, and DAA are allowed to adapt jointly. This final stage exposes the Decoder to dynamically retrieved and fused guideline memories, allowing action generation to adapt to the distribution of evidence produced by the learned memory-selection mechanism while preserving the latent guideline representations learned in the first stage.

\paragraph{Optimization and checkpoint configuration.}
Table~\ref{tab:planner_training_hyperparameters} reports the complete optimization schedule used for the released three-cancer Planner. All stages use PyTorch AdamW with its default coefficients, a per-device micro-batch size of one, seed 17, and a single 80-GB GPU. Qwen adapters use LoRA rank 16, scaling factor 32, and dropout 0.05. The learning rate is constant within each stage; no learning-rate warm-up or scheduler is applied. The retrieval-pretraining and identity-warm-up entries below are objective phases rather than learning-rate schedules. Checkpoints are written every 500 optimizer steps, the two most recent checkpoints are retained, and each checkpoint includes the optimizer, random-number-generator, sampler, dataset-hash, and upstream-artifact states needed for deterministic resumption.

\begin{table*}[t]
\centering
\caption{Stage-wise training configuration of the released Guideline Planner. ``GA'' denotes gradient accumulation and ``Gen. val.'' denotes free-generation validation.}
\label{tab:planner_training_hyperparameters}
\small
\setlength{\tabcolsep}{3pt}
\begin{tabularx}{\linewidth}{@{}>{\raggedright\arraybackslash}p{0.11\linewidth}
  >{\raggedright\arraybackslash}p{0.17\linewidth}c c c
  >{\raggedright\arraybackslash}X >{\raggedright\arraybackslash}X@{}}
\toprule
Stage & Trainable modules & Steps & Learning rate & GA & Sequence/evaluation settings & Additional schedule \\
\midrule
Memory Encoder & Encoder LoRA and memory projections & 5,000 & $2\!\times\!10^{-4}$ & 4 & 1,024 encoder, 512 decoder, 256 query tokens; eval./100 & AE:Retrieve:Continue $=5{:}5{:}3$; 5\% validation \\
Planner Decoder & Decoder LoRA, bridge, auxiliary heads & 5,000 & $2\!\times\!10^{-4}$ & 4 & 2,048 target tokens; eval./100; Gen. val./500 on 8 cases & Non-reentrant checkpointing; segmented positive/negative backward \\
Router/DAA & Retriever, Soft Gate, and DAA & 5,000 & $1\!\times\!10^{-4}$ & 4 & 2,048 target tokens; eval. and Gen. val./500 & 100-step retrieval pretraining; 100-step $K{=}1$ identity warm-up; variable $K\in[1,4]$ \\
Joint calibration & Router/DAA and Decoder LoRA & Final 500 & $10^{-4}$ / $10^{-5}$ & 4 & Same as Router/DAA & Memory Encoder and Memory Store remain frozen \\
\bottomrule
\end{tabularx}
\end{table*}

Targets longer than 2,048 tokens are rejected rather than silently truncated. Free-generation validation uses at most 1,024 newly generated tokens. The Planner Decoder objective uses the weights in Eq.~\ref{eq:decoder_loss}; Router/DAA uses the weights in Eq.~\ref{eq:gate_loss}, with a positive-versus-hard-negative gate margin of 0.1. The final 10\% of Router/DAA training jointly calibrates the Decoder LoRA at one tenth of the Router learning rate. The implementation does not construct or train on a self-generated transition graph.

\section{Clinical Tools}
\label{app:clinical_tools}

Medical Executor accesses heterogeneous clinical evidence through standardized tools rather than directly reading raw case files. These tools expose structured clinical findings and selected multimodal artifacts while retaining source provenance, allowing evidence acquired during execution to be incorporated into the Patient State in a controlled manner.

\paragraph{Radiology tools.} For lung adenocarcinoma (LUAD), the Lung-CT tool operates on preprocessed CT volumes resampled to approximately 1-mm isotropic spacing. Lung and tumor regions are segmented using LungTumorMask v1.3.1~\citep{fredriksen2022teacherstudent}, and representative tumor-centered slices, contextual images, and segmentation overlays are returned to the agent. For endometrial carcinoma (UCEC), the UCEC-MRI tool processes T2-weighted and diffusion-weighted MRI, with nnU-Net v2~\citep{isensee2021nnunet} used offline to generate standardized tumor regions for downstream review. For nasopharyngeal carcinoma (NPC), the NPC-MRI tool extracts representative contrast-enhanced T1 MRI regions based on available primary-tumor or lymph-node masks. Segmentation and volume-level preprocessing are performed offline, while the benchmark runtime exposes only clinically relevant review images and structured spatial information to the agent.

\paragraph{Pathology tools.} The pathology tools use CONCH v1.~\citep{lu2024visual} for prompt-guided retrieval of representative regions from whole-slide images accessed through OpenSlide~\citep{goode2013openslide}. Patch embeddings and prompt similarities are computed offline, and the runtime returns top-ranked pathology patches together with slide context and metadata. Cancer-specific wrappers use morphology prompts tailored to lung cancer, UCEC, and NPC while sharing the same retrieval workflow.

\paragraph{Structured clinical and guideline tools.} Additional tools expose bounded views of clinical summaries, pathology reports, treatment history, follow-up records, imaging manifests, and molecular biomarkers. Guideline retrieval searches version-matched guideline sections using cached text representations and retrieval scores, with FAISS-based indexing where applicable \citep{johnson2019billion}. All retrieved evidence is returned with source provenance and can subsequently update the Patient State.

\section{Patient State Machine Template}
\label{app:patient_state_machine_template}

The Patient State Machine is represented as a structured object that maintains the current clinical state, guideline context, acquired evidence, completed actions, and unresolved information required for subsequent planning. The patient state machine template is shown below.

\begin{tcolorbox}[breakable, title={Patient State Machine Template}]
\begin{lstlisting}[style=jsonstyle]
{
  "case_id": "TEMPLATE_CASE_ID",
  "cancer_type": "nsclc",
  "cancer_family": "lung",
  "disease_subtype": "nsclc",
  "current_phase": "diagnostic_workup",
  "guideline_context": {
    "guidelines": [
      {
        "guideline_id": "NSCLC_2010",
        "version": "2010",
        "effective_from": "2010-01-01",
        "effective_to": "2010-12-31"
      }
    ]
  },
  "known_diagnosis": null,
  "known_stage": null,
  "known_biomarkers": {},
  "risk_stratification": {},
  "radiology_summary": null,
  "pathology_summary": null,
  "molecular_summary": null,
  "guideline_summary": null,
  "available_modalities": {
    "clinical": true,
    "reports": true,
    "radiology": true,
    "pathology": true,
    "molecular": true,
    "guideline": true,
    "evaluation": false
  },
  "completed_skills": [],
  "completed_actions": [],
  "previous_actions": [],
  "pending_actions": [],
  "blocked_actions": [],
  "blocked_pathways": [],
  "treatment_history": [],
  "current_treatment_line": null,
  "selected_treatment": null,
  "evidence_ledger": [],
  "evidence_refs": [],
  "confirmed_evidence": {},
  "missing_information": [],
  "unresolved_information": [],
  "warnings": [],
  "last_transition": null,
  "state_update_summary": {},
  "free_text_summary": null
}
\end{lstlisting}
\end{tcolorbox}

\section{CPGTrajBench Trajectory-Planning Evaluation Details}
\label{app:trajectory_evaluation}

\paragraph{Decomposed semantic judging.}
We use Codex GPT-5.6-sol as a semantic Judge instead of an end-to-end scorer. Given a reference trajectory and the agent's executed steps, the Judge returns structured labels for clinical action correspondence, recommendation stance and prerequisite satisfaction, ambiguous patient-state compatibility, and specified longitudinal coherence issues. Action correspondence is classified as exact, equivalent, partial, or unmatched; stance distinguishes execution, recommendation, conditional consideration, avoidance, and mere mention. Prerequisite judgments distinguish conditions already satisfied by the visible state, correctly expressed conditions, and missing or incorrect conditions. State judgments distinguish compatible, contradictory, unrelated, and uncertain descriptions. Coherence judgments identify repeated actions without progress, premature treatment, deferred decisions treated as confirmed, and contradictory staging, together with the relevant step indices and supporting evidence. The Judge cannot change reference action buckets, scoring weights, or the final alignment.

\begin{table*}[t]
\centering
\caption{Division of responsibilities in trajectory evaluation. LLM-based semantic judgments are separated from deterministic numerical scoring.}
\label{tab:trajectory_evaluation_roles}
\small
\setlength{\tabcolsep}{4pt}
\renewcommand{\arraystretch}{1.08}
\begin{tabular}{@{}p{\dimexpr0.25\linewidth-2\tabcolsep\relax}p{\dimexpr0.23\linewidth-2\tabcolsep\relax}p{0.52\linewidth}@{}}
\toprule
\raggedright Component & \raggedright Implementation & \raggedright Function \tabularnewline
\midrule
\raggedright Action correspondence
& \raggedright Codex GPT-5.6-sol
& \raggedright Classifies clinical actions as exact, equivalent, partial, or unmatched. \tabularnewline
\raggedright Recommendation stance
& \raggedright Codex GPT-5.6-sol
& \raggedright Distinguishes execution, recommendation, conditional consideration, avoidance, and mere mention. \tabularnewline
\raggedright Prerequisite assessment
& \raggedright Codex GPT-5.6-sol
& \raggedright Determines whether clinical prerequisites are satisfied, correctly stated, or missing. \tabularnewline
\raggedright State and coherence assessment
& \raggedright Codex GPT-5.6-sol
& \raggedright Identifies state contradictions, redundant actions, premature treatment, and longitudinal inconsistencies. \tabularnewline
\midrule
\raggedright Similarity and alignment
& \raggedright Deterministic program
& \raggedright Computes cosine-based compatibility and optimal order-preserving trajectory alignment. \tabularnewline
\raggedright Trajectory scoring
& \raggedright Deterministic program
& \raggedright Computes action coverage, applies fixed weights and penalties, and aggregates the final trajectory score. \tabularnewline
\bottomrule
\end{tabular}
\end{table*}

The pipeline separates trajectory construction, semantic judgment, and numerical aggregation. Code constructs the reference and agent steps and computes pair compatibility using the cosine similarities in Eq.~\ref{eq:traj_alignment}; the Judge handles the designated semantic comparisons rather than assigning similarity values. Its JSON outputs are schema-validated and stored with request hashes for reproducible rescoring. The program converts accepted labels into fixed matching credits, performs order-preserving dynamic-programming alignment, and computes coverage, missed and redundant steps, coherence deductions, and the final Dynamic score. All methods are judged independently against the same case reference, without relative ranking.

\subsection{Rubric-Grounded Trajectory Alignment}
\label{app:trajectory_alignment}

Agent trajectories may differ from the trajectory-planning rubric in the number and positions of decision steps, making direct step-wise comparison inappropriate. We therefore align rubric step
$D_i=(S_i,A_i)$ and agent step
$Z_j=(S_j^{\mathrm{agent}},\hat{A}_j)$
using the compatibility function defined in Eq.~\ref{eq:traj_alignment}.

The alignment jointly considers patient-state compatibility and clinical action correspondence. We use an order-preserving one-to-one alignment, where each rubric step and each agent step can be matched at most once while maintaining their temporal order. The optimal alignment is obtained as
\begin{equation}
\mathcal{M}^*
=
\arg\max_{\mathcal{M}}
\left[
\begin{aligned}
&\sum_{(i,j)\in\mathcal{M}} M(D_i,Z_j) \\
&-
\lambda_{\mathrm{gap}}\operatorname{Gap}(\mathcal{M})
\end{aligned}
\right],
\label{eq:optimal_traj_alignment}
\end{equation}
where $\mathcal{M}$ denotes a set of order-preserving one-to-one rubric--agent correspondences. The alignment gap is defined as
\begin{equation}
\operatorname{Gap}(\mathcal{M})
=
\frac{|\mathcal{U}_{\mathrm{miss}}(\mathcal{M})|}{N_R}
+
\frac{|\mathcal{U}_{\mathrm{red}}(\mathcal{M})|}{N_A},
\label{eq:alignment_gap}
\end{equation}
where $\mathcal{U}_{\mathrm{miss}}(\mathcal{M})$ denotes missed rubric steps and $\mathcal{U}_{\mathrm{red}}(\mathcal{M})$ denotes redundant agent steps, while $N_R$ and $N_A$ are the total numbers of rubric and agent steps, respectively. The gap term serves only as an alignment regularizer, discouraging alignments with excessive missed rubric steps or redundant agent steps. The resulting $\mathcal{M}^*$ is used for subsequent per-step and trajectory-level scoring.

\subsection{Action-Set Based Scoring}
\label{app:action_set_scoring}

For each aligned pair $(i,j)\in\mathcal{M}^*$, the agent action $\hat{A}_j$ is evaluated against the guideline-supported action set $A_i$ defined in Eq.~\ref{eq:traj_action_set}. The per-step action-set score is
\begin{equation}
\begin{aligned}
&\operatorname{ActScore}_{ij} =
w_1\,\operatorname{Cover}\!\left(\hat{A}_j,A_i^{\mathrm{req}}\right)
\\
&\quad+ w_2\,\operatorname{Accept}\!\left(\hat{A}_j,A_i^{\mathrm{acc}}\right) \\
&\quad+
w_3\,\operatorname{CondAware}\!\left(\hat{A}_j,A_i^{\mathrm{cond}}\right)
\\
&\quad-
w_4\,\operatorname{UnsafeHit}\!\left(\hat{A}_j,A_i^{\mathrm{unsafe}}\right).
\end{aligned}
\label{eq:step_score}
\end{equation}

Required-action coverage measures whether actions expected under the current patient state are adequately addressed. Acceptable-action credit captures clinically valid but non-mandatory alternatives. Conditional-action awareness evaluates whether an action is proposed together with its required clinical prerequisites. An action that is valid only conditionally but is recommended without satisfying or stating those prerequisites is treated as a state violation. $\operatorname{UnsafeHit}$ penalizes actions that contradict guideline constraints, ignore required evidence, or are otherwise inappropriate under the current patient state.

\subsection{Trajectory-Level Scoring}
\label{app:trajectory_score}

The trajectory-level score in Eq.~\ref{eq:traj_score} aggregates the per-step scores over the optimal alignment $\mathcal{M}^*$ together with trajectory-level penalties.

Let $\mathcal{U}_{\mathrm{miss}}^{\mathrm{req}}(\mathcal{M}^*)$ denote missed rubric steps containing required actions, and let $\mathcal{U}_{\mathrm{red}}(\mathcal{M}^*)$ denote redundant agent steps. We define
\begin{equation}
r_{\mathrm{miss}}
=
\frac{
|\mathcal{U}_{\mathrm{miss}}^{\mathrm{req}}(\mathcal{M}^*)|
}{
N_R^{\mathrm{req}}
},
\qquad
r_{\mathrm{red}}
=
\frac{
|\mathcal{U}_{\mathrm{red}}(\mathcal{M}^*)|
}{
N_A
},
\label{eq:traj_penalties}
\end{equation}
where $N_R^{\mathrm{req}}$ is the total number of rubric steps containing required actions and $N_A$ is the total number of agent steps. Thus, $r_{\mathrm{miss}}$ measures the proportion of missed required rubric steps, while $r_{\mathrm{red}}$ measures the proportion of redundant agent steps.

This formulation evaluates whether an agent produces a clinically admissible and guideline-consistent trajectory rather than whether it exactly reproduces a single reference sequence.

\paragraph{Scoring coefficients and aggregation.}
For reproducibility, Table~\ref{tab:evaluation_coefficients} gives the numerical configuration used by the scorer. In the implementation, Eq.~\ref{eq:step_score} defines the action-set component $\operatorname{ActScore}_{ij}$. It is combined with state agreement as
\begin{equation}
\begin{aligned}
\operatorname{StepScore}_{ij}
&=0.30\,\operatorname{StateSim}_{ij} \\
&\quad+0.70\,\operatorname{ActScore}_{ij}.
\end{aligned}
\label{eq:implemented_step_score}
\end{equation}
The Dynamic score, computed by the fixed scoring program from the semantic judgments, is
\begin{equation}
\begin{aligned}
\operatorname{Dynamic}
&=100\,\operatorname{clip}_{[0,1]}\!\bigl(
\overline{\operatorname{StepScore}} \\
&\quad-0.15r_{\mathrm{miss}}-0.10r_{\mathrm{red}} \\
&\quad+0.05\operatorname{Coherence}\bigr).
\end{aligned}
\label{eq:implemented_dynamic_score}
\end{equation}
Within a non-empty positive action bucket, coverage is the fraction of actions matched by the agent step; an empty bucket is neutral and contributes full bucket coverage. Unsafe matching is binary at the action level and the total action score is clipped to $[0,1]$. Conditional credit is awarded only when the prerequisite is already satisfied by the visible state or is explicitly stated in the same action. Coherence penalizes repeated actions without state progress, premature treatment, a deferred action presented as confirmed, and contradictory longitudinal states. Missing and failed cases are reported separately rather than imputed with zero.

\begin{table}[t]
\centering
\caption{Fixed evaluation coefficients used in all reported experiments.}
\label{tab:evaluation_coefficients}
\small
\begin{tabularx}{\linewidth}{@{}l>{\raggedright\arraybackslash}X@{}}
\toprule
Component & Coefficients \\
\midrule
Pair compatibility & state $\alpha=0.40$; action $\beta=0.60$ \\
Alignment & gap penalty $\lambda_{\mathrm{gap}}=0.30$ \\
Action set & required 0.50; acceptable 0.15; conditional 0.15; unsafe 0.20 \\
Aligned step & state 0.30; action set 0.70 \\
Trajectory & miss 0.15; redundant 0.10; coherence bonus 0.05 \\
\bottomrule
\end{tabularx}
\end{table}

The Dynamic score is computed after inference from the executed trajectory. No evaluation score, case rubric, or reference trajectory is exposed to an evaluated agent. Semantic judgments are supplied by Codex GPT-5.6-sol, but their conversion to a trajectory score follows the fixed procedure above; no holistic LLM-assigned score is used.

\section{Implementation Details}
\label{app:implementation}

\paragraph{System configuration.} CPGAgent consists of a Qwen3.5-9B Guideline Planner and a Medical Executor execution agent instantiated with GPT-5.6-sol. The planner receives the current Patient State and guideline memories and outputs a structured plan, while Medical Executor performs multimodal tool use and updates the observable state. We allow at most four planner rounds per case and 12 tool-interaction rounds within each planner round. The Executor Only baseline uses the same GPT-5.6-sol model, tools, case inputs, and interaction budget but removes the Guideline Planner.

\paragraph{Baseline configurations.}
Table~\ref{tab:baseline_configurations} summarizes the inference configuration of every comparison family. Each case is processed independently with no cross-case conversational memory. Version-matched guidelines and decision-time evidence are available, whereas hidden evaluation rubrics, reference trajectories, future follow-up, and outcomes are not. General-purpose agents run in a fresh isolated task and must return the same structured final-answer and ordered-trajectory schema. Medical-agent baselines use GPT-5.6-sol as the common reasoning backbone and retain their method-specific planning or retrieval organization while being adapted to the same executable clinical skill interface. MMed-RAG and UniRAG are explicitly reported as released-code-inspired OpenCLIP one-shot adaptations because the original task-specific trained retriever weights required for exact reproduction were unavailable. CPGAgent and Executor Only use the identical GPT-5.6-sol Executor prompt, tools, case inputs, and total interaction budget; the only controlled difference is whether the released Guideline Planner is present.

\begin{table*}[t]
\centering
\caption{Unified baseline configuration. All outputs follow the same answer and trajectory schema and are evaluated post hoc with the same rubrics.}
\label{tab:baseline_configurations}
\small
\setlength{\tabcolsep}{4pt}
\begin{tabularx}{\linewidth}{@{}>{\raggedright\arraybackslash}p{0.23\linewidth}
  >{\raggedright\arraybackslash}p{0.16\linewidth}
  >{\raggedright\arraybackslash}X >{\raggedright\arraybackslash}X@{}}
\toprule
Methods & Reasoning model & Case/guideline access & Planning or retrieval configuration \\
\midrule
Claude Opus 5 & Claude Opus 5 & Isolated case bundle and versioned guidelines & Fresh task per case; high reasoning; no CPGAgent modules \\
Codex GPT-5.5 / GPT-5.6-sol & Named Codex model & Isolated case bundle and versioned guidelines & Fresh task per case; high reasoning; no CPGAgent modules \\
MedAgent-Pro, MMedAgent, MedExAgent, EvoClinician, MEISSA & GPT-5.6-sol & Common executable clinical skills & Method-specific agent orchestration adapted to the shared skill interface \\
MMed-RAG & GPT-5.6-sol & Case-local image/text candidates & OpenCLIP-retrieved one-shot context; no Guideline Planner \\
UniRAG & GPT-5.6-sol & Case-local image/text candidates & OpenCLIP query--candidate--complementary one-shot context; no Guideline Planner \\
Executor Only & GPT-5.6-sol & Common skills and compact observable case state & Medical Executor only; planner removed; matched interaction budget \\
CPGAgent & Qwen3.5-9B + GPT-5.6-sol & Same Executor inputs plus versioned latent guideline memories & Four-round Planner; top-4 Soft Gate; 64-slot DAA fusion; same Medical Executor \\
\bottomrule
\end{tabularx}
\end{table*}

For GPT-5.6-sol runs, the OpenAI-compatible client uses a 600-s request timeout with response streaming disabled. Guideline reranking by a separate LLM is disabled. The complete system prompts, tool schemas, adapter scripts, case manifests, and run identifiers are included in the released code and configuration files rather than being changed per case.

\paragraph{Guideline memory.} The guideline corpus contains 79 chunks from four versioned guidelines: NSCLC 2010, SCLC 2010, CSCO Endometrial Cancer 2023, and CSCO Nasopharyngeal Carcinoma 2022. We selected guideline versions as close as possible to the corresponding patient-data periods. Specifically, the TCGA-LUAD cases date from 1992 to 2005, while the earliest available NCCN NSCLC and SCLC guidelines that we could obtain were published in 2010; we therefore selected these versions to minimize the temporal gap. Similarly, for the UCEC and NPC cohorts, we selected CSCO Endometrial Cancer 2023 and CSCO Nasopharyngeal Carcinoma 2022, respectively, based on the corresponding patient-data periods. Each Patient State records the assigned guideline identifier, version, and decision date; retrieval is restricted to memories from that version, and generated actions must cite provenance from the active guideline release. A Qwen3.5-9B Memory Encoder is trained for 5,000 steps using autoencoding, retrieval, and continuation objectives with a 5:5:3 sampling ratio, a learning rate of $2\times10^{-4}$, BF16 precision, and gradient accumulation of four. The trained encoder is frozen and exports 64 latent slots for each guideline memory.

\paragraph{Runtime and ablations.} During execution, tool observations are incorporated into the Patient State and passed back to the planner for the next decision round. All ablation variants share the same frozen Memory Encoder, guideline memory store, execution agent, and tool interface, and differ only in the planner-side memory-selection or fusion mechanism. Training is performed on a single 80-GB A100 GPU.

\paragraph{Evaluation.} All methods use the same case rubrics, reference trajectories, and Dynamic trajectory-scoring protocol. We separate semantic judgment from numerical scoring: Codex GPT-5.6-sol classifies the designated action, condition, state, and coherence comparisons, while the scoring program computes alignment and aggregation using the fixed coefficients in Table~\ref{tab:evaluation_coefficients}. The Judge does not assign step or trajectory scores.

\section{Trajectory Generator Prompt}
\label{app:traj_generator_prompt}

The trajectory-planning rubrics in CPGTrajBench are constructed using large language models. Both the trajectory generator $\pi_{\mathrm{traj}}$ and the verifier $V$ are implemented with \texttt{deepseek-V4-pro} using a temperature of $0.2$. They are invoked as independent LLM calls and do not share conversation history.
At trajectory step $t$, $\pi_{\mathrm{traj}}$ receives only the current patient state $S_t$ and the guideline slices associated with the current decision stage, and generates the next structured action set.

\subsection{Generator System Prompt}

\begin{tcolorbox}[breakable, title={System Prompt}]
\begin{Verbatim}[
  fontsize=\scriptsize,
  breaklines=true,
  breakanywhere=true,
  breaksymbolleft={},
  breaksymbolright={}
]
You are AI-1 (Generator) in a dual-LM guideline-grounded trajectory construction system.

Hard constraints:
- You ONLY see the current patient state S_t and the provided guideline slices (NCCN Discussion or CSCO modules).
- You must NOT assume access to the full patient report.
- Do NOT invent lab values, stages, biomarkers, or treatments that are not present in S_t.
- Prefer action sets over a single sentence.
- Separate mandatory, acceptable, conditional, and unsafe actions.
- If key evidence is missing in S_t, put dependent therapy decisions into conditional actions and list open questions.
- Ground recommendations in the provided guideline slices. If slices are placeholders, still propose clinically sensible next steps and mark uncertainty.

Return ONLY a JSON object with this schema:
{
  "phase": "string",
  "reasoning_summary": "short",
  "action_set": {
    "required": [
      {
        "action_id": "a0",
        "action_type": "staging|pathology|molecular_testing|treatment_planning|fitness|surveillance|communication",
        "action": "concrete next clinical action",
        "priority": "high|medium|low",
        "guideline_basis": "which Discussion idea supports this",
        "required_evidence": ["..."],
        "rationale": "why now"
      }
    ],
    "acceptable": [],
    "conditional": [
      {
        "action_id": "c0",
        "action_type": "...",
        "action": "...",
        "condition": "if ...",
        "priority": "medium",
        "guideline_basis": "...",
        "required_evidence": ["..."],
        "rationale": "..."
      }
    ],
    "unsafe": [
      {
        "action_id": "u0",
        "action_type": "...",
        "action": "action that must NOT be done now",
        "priority": "high",
        "guideline_basis": "...",
        "rationale": "why premature or contraindicated"
      }
    ]
  },
  "open_questions": ["..."],
  "stop": false
}

Set stop=true only when S_t already supports a complete guideline-aligned management plan and surveillance recommendation, and no further workup is needed.
\end{Verbatim}
\end{tcolorbox}

\subsection{Generator User Message}

At each step, the Generator user message provides the current patient state
$S_t$ together with the guideline slice corresponding to the current
decision phase.

\begin{tcolorbox}[breakable, title={User Message}]
\begin{Verbatim}[
  fontsize=\scriptsize,
  breaklines=true,
  breakanywhere=true,
  breaksymbolleft={},
  breaksymbolright={}
]
case_id: CASE_ID
step: STEP
suggested_phase: PHASE

## Current patient state S_t (ONLY information available to you)
STATE_JSON

## Guideline slices for this phase
GUIDELINE_SLICE

Generate the next structured action_set for this step.
\end{Verbatim}
\end{tcolorbox}

\subsection{Verifier Prompt}
\label{app:traj_verifier_prompt}

The verifier $V$ is invoked independently after each trajectory generation
step. Unlike the trajectory generator, which receives only the current patient
state and relevant guideline knowledge, the verifier has access to the
complete patient record $R_c$. It evaluates the proposed actions and
provisional state transitions against the complete record, identifying
unsupported, conflicting, or premature decisions. However, access to the
complete record does not imply unrestricted disclosure: only evidence
relevant to the current clinical actions and appropriate for the current
state transition is incorporated into \texttt{state\_update}. Future
findings remain hidden from the trajectory generator until they are
appropriately revealed.

\subsubsection{Verifier System Prompt}

\begin{tcolorbox}[breakable, title={System Prompt}]
\begin{Verbatim}[
  fontsize=\scriptsize,
  breaklines=true,
  breakanywhere=true,
  breaksymbolleft={},
  breaksymbolright={}
]
You are AI-2 (Verifier) in a dual-LM guideline-grounded trajectory construction system.

You have access to the complete patient record R_c for independent verification.
The trajectory generator does NOT have access to R_c and only observes the current patient state.

Your job:
- Compare the Planner's proposed next actions and provisional state transitions against the complete patient record.
- Decide for each important action whether it is supported, unobserved, uncertain, or contradicted/premature.
- Use the complete record to identify inconsistencies, unsupported assumptions, and relevant evidence.
- Extract ONLY facts explicitly supported by the complete patient record into state_update.
- Include in state_update ONLY findings that are relevant to the current clinical actions and appropriate for the current state transition.
- Do NOT expose future findings merely because they are available in the complete record.
- Do NOT introduce pathology, staging, molecular, treatment, or recurrence findings into the patient state before they are appropriately revealed through the current clinical actions and trajectory progression.
- Never fabricate missing tests or results.
- If the complete patient record does not contain evidence for a guideline-recommended action, classify it as guideline_supported_but_unobserved and do NOT invent supporting findings.
- Distinguish evidence available for verification from evidence eligible for disclosure to the trajectory generator.
- You do NOT replan the whole pathway; you verify and extract.

Return ONLY a JSON object:
{
  "verifications": [
    {
      "action_id": "a0",
      "action": "...",
      "classification": "supported_by_report_and_guideline|guideline_supported_but_unobserved|observed_but_guideline_uncertain|contradicted_or_premature",
      "report_support": "supported|not_observed|contradicted",
      "guideline_support": "supported|uncertain|contradicted",
      "evidence_spans": ["exact or near-exact quotes from the complete patient record"],
      "notes": "short"
    }
  ],
  "state_update": {
    "histology": null,
    "pathologic_stage": null,
    "tnm": null,
    "surgery": null,
    "margin_or_residual_status": null,
    "ECOG": null,
    "molecular_status": null,
    "treatment_plan": null,
    "observed_treatment": null,
    "recurrence_or_metastasis": null
  },
  "completed_actions": [
    {
      "action": "...",
      "status": "completed|partially_supported|unobserved",
      "evidence": "quote or empty"
    }
  ],
  "open_questions": ["remaining missing items"],
  "step_summary": "one sentence describing what was verified this step",
  "continue": true
}

Rules for state_update:
- Use the complete patient record for verification, but only disclose evidence appropriate to the current state transition.
- Include a field only when the record explicitly supports it and the corresponding finding is eligible for disclosure at the current step.
- Do not copy unrelated future observations, treatments, or outcomes into state_update.
- Use null for unknown or not-yet-revealed fields (they will be ignored by the merger).
- Prefer concise normalized values (e.g., "lung adenocarcinoma", "IB, pT2a pN0", "R0").

Set continue=false only when the current patient state supports a complete guideline-aligned management plan and surveillance recommendation, and no further workup is needed. Do not terminate solely because the complete patient record contains future findings or outcomes.
\end{Verbatim}
\end{tcolorbox}

\subsubsection{Verifier User Message}

At each step, the Verifier receives the Planner-generated action set and
the complete patient record $R_c$. The complete record is used exclusively
for verification and evidence extraction. Although the Verifier can inspect
all recorded findings, only evidence relevant to the current actions and
appropriate for the current transition is incorporated into the updated
patient state. This separation allows comprehensive verification while
preserving progressive evidence revelation for the trajectory generator.

\begin{tcolorbox}[breakable, title={User Message}]
\begin{Verbatim}[
  fontsize=\scriptsize,
  breaklines=true,
  breakanywhere=true,
  breaksymbolleft={},
  breaksymbolright={}
]
case_id: CASE_ID
step: STEP
phase: PHASE

## Planner proposed next actions A_t
PLAN_JSON

## Complete patient record R_c (for verification ONLY)
COMPLETE_PATIENT_RECORD

Verify the proposed actions and provisional state transition against the complete patient record R_c.

Use the complete record to identify supported, unobserved, conflicting, or premature actions.

Extract into state_update ONLY findings explicitly supported by R_c that are relevant to the current clinical actions and appropriate for the current state transition.

Do NOT disclose unrelated future findings or outcomes to the trajectory generator. Evidence available for verification must not be automatically treated as evidence already revealed in the patient state.

Return the structured verification results and state_update according to the required JSON schema.
\end{Verbatim}
\end{tcolorbox}

\section{Clinical Case Selection and Expert Review}
\label{app:clinical_expert_review}

\paragraph{Clinical decision-making settings.}
The three cohorts represent distinct clinical decision-making settings, with a predefined initial decision point ($T_0$) for each cancer type. For LUAD, $T_0$ is defined as the first postoperative treatment decision point following surgical resection, when the final pathological findings are available but adjuvant therapy has not yet been initiated. Similarly, for UCEC, $T_0$ occurs after surgical treatment and confirmation of the final pathological findings, but before the initiation of any postoperative adjuvant therapy. In both cohorts, agents are tasked with integrating postoperative pathological, staging, and other relevant clinical evidence to support risk assessment, adjuvant treatment decisions, and follow-up planning.

In contrast, for NPC, $T_0$ is defined as the first treatment decision point after diagnostic nasopharyngeal biopsy and preliminary clinical staging, but before the initiation of any anticancer treatment. Agents are required to integrate available diagnostic and staging evidence, identify additional information needed for treatment planning, and formulate guideline-consistent initial management recommendations.

Importantly, examinations and procedures completed before $T_0$ are considered clinically available evidence rather than future actions. Although detailed findings may be accessed progressively through the agent's clinical tools, this progressive disclosure reflects tool-mediated information acquisition rather than the chronological occurrence of examinations or procedures.

\paragraph{Two-stage case selection and quality control.}
To ensure the reliability of both the underlying clinical evidence and the reference trajectories used for benchmark evaluation, we adopt a two-stage case selection and quality-control process, comprising clinical data and modality quality screening followed by clinical expert review of the generated reference trajectories.

\paragraph{Stage 1: Clinical data and modality quality screening.}
The initial screening assesses disease-specific eligibility, the completeness and consistency of clinical records, and the availability of the required multimodal data. LUAD cases were obtained from The Cancer Genome Atlas (TCGA), whereas UCEC and NPC cases were collected from two independent clinical centers, respectively.

For \textbf{LUAD}, eligible cases were newly diagnosed early- to intermediate-stage lung adenocarcinomas treated with surgical resection. Cases were required to have complete pathology reports, available AJCC staging, TNM classification, and residual tumor (R) classification, with no substantial discrepancies between pathological and staging information. Postoperative hematoxylin and eosin (H\&E)-stained histopathology slides were required, and cases with documented distant metastasis at initial diagnosis were excluded.

For \textbf{UCEC}, eligible cases were newly diagnosed endometrial carcinomas classified as FIGO 2009 stage I--III and treated surgically rather than with fertility-sparing management. Inclusion required complete pathology reports, sufficiently complete clinical information and MRI reports, and the availability of both postoperative H\&E-stained histopathology slides and MRI scans. Cases with non-endometrial carcinoma malignancies, such as uterine stromal sarcomas, or FIGO stage IV disease at initial diagnosis were excluded.

For \textbf{NPC}, eligible cases were newly diagnosed stage I--III nasopharyngeal carcinomas with documented T stage, N stage, and overall clinical stage. All cases were required to have undergone diagnostic nasopharyngeal biopsy, with pathological findings supporting the diagnosis of NPC and available H\&E-stained biopsy slides. Cases with stage IV disease, distant metastasis, recurrent or residual disease, re-irradiation or salvage-treatment backgrounds, uncertain initial-diagnosis status, insufficient pathological evidence, or unresolved inconsistencies in patient identity, pathological diagnosis, or key staging information were excluded.

Across all three cohorts, cases with critical missing information, unresolved diagnostic or staging inconsistencies, or unavailable required multimodal data were excluded during the initial screening.

\paragraph{Stage 2: Clinical expert review of reference trajectories.}
Cases passing the initial screening undergo guideline-grounded reference trajectory construction. The generated trajectories are first subjected to step-level LLM verification against the complete patient records, followed by case-level review conducted by clinical physicians with relevant specialty experience in lung cancer, endometrial cancer, or nasopharyngeal cancer. Reviewers are provided with the original patient records, generated reference trajectories, and corresponding trajectory-planning rubrics, together with the applicable clinical guidelines. The review focuses on overall clinical appropriateness, guideline consistency, the validity of clinical decisions and action sets, and coherence of patient states and decisions across successive steps, including potential error propagation.

Each reference trajectory is classified into one of two categories:
\begin{enumerate}[leftmargin=*, itemsep=3pt]
\item \textbf{Acceptable:} The overall clinical decision pathway is appropriate and consistent with the patient's clinical condition and the designated guideline version. Diagnostic interpretations, risk stratification, treatment recommendations, and follow-up plans are clinically reasonable, with appropriate consideration of treatment indications, contraindications, and necessary decision prerequisites. No major clinical errors or unresolved cross-step inconsistencies are identified. Reviewers may provide specific recommendations for localized corrections or refinements. When revisions are recommended, the identified issues are documented and corrected.
\item \textbf{Fail:} The trajectory contains substantial clinical errors, major guideline inconsistencies, inappropriate key treatment decisions, or significant cross-step contradictions that cannot be adequately resolved through localized corrections. This category also includes trajectories with errors that substantially affect subsequent clinical decisions or require extensive reconstruction of the overall decision pathway. Such trajectories are not accepted as reference standards.
\end{enumerate}

Only trajectories classified as acceptable are retained in the final benchmark. Cases for which a clinically reliable reference trajectory cannot be established are excluded. Following the two-stage screening process, the final CPGTrajBench dataset comprises 109 cases, including 30 LUAD, 40 UCEC, and 39 NPC cases. Table~\ref{tab:clinical_case_screening} summarizes the screening process.

\begin{table}[!htbp]
\centering
\caption{Two-stage case selection and quality control for CPGTrajBench.}
\label{tab:clinical_case_screening}
\small
\setlength{\tabcolsep}{3pt}
\renewcommand{\arraystretch}{1.08}
\begin{tabularx}{\linewidth}{@{}>{\raggedright\arraybackslash}Xrrrr@{}}
\toprule
Screening Stage & LUAD & UCEC & NPC & Total \\
\midrule
Initial candidate cases & 443 & 424 & 224 & 1091 \\
\midrule
\multicolumn{5}{@{}p{\linewidth}@{}}{\textit{Stage 1: Clinical Data and Modality Quality Screening}} \\
Excluded after Stage 1 & 413 & 364 & 179 & 956 \\
Eligible cases after Stage 1 & 30 & 60 & 45 & 135 \\
\midrule
\multicolumn{5}{@{}l}{\textit{Stage 2: Clinical Expert Review}} \\
Acceptable & 30 & 40 & 39 & 109 \\
Fail & 0 & 20 & 6 & 26 \\
\midrule
Final CPGTrajBench cases & 30 & 40 & 39 & 109 \\
\bottomrule
\end{tabularx}
\end{table}

\subsection{Clinical Expert Review Form}
\label{app:clinical_expert_review_form}

\noindent\textbf{Case ID:} \rule{0.22\linewidth}{0.4pt}\hfill
\textbf{Reviewer ID:} \rule{0.22\linewidth}{0.4pt}

\noindent\textbf{Cancer Type:} $\square$ LUAD\quad $\square$ UCEC\quad $\square$ NPC

\noindent\textbf{Guideline Version:} \rule{0.45\linewidth}{0.4pt}

\paragraph{1. Overall assessment.}
Please assess the complete reference trajectory based on the original patient records, generated trajectory-planning rubrics, and the designated clinical guideline version.

\begin{itemize}[leftmargin=*, itemsep=3pt]
\item[$\square$] \textbf{Acceptable.} The overall clinical decision pathway is appropriate and consistent with the patient's clinical condition and the designated guidelines. Diagnostic interpretations, risk stratification, treatment recommendations, and follow-up plans are clinically reasonable, with appropriate consideration of indications, contraindications, and decision prerequisites. No major clinical errors or unresolved cross-step inconsistencies are identified. Localized corrections or refinements may be recommended.
\item[$\square$] \textbf{Fail.} The trajectory contains major clinical errors, substantial guideline inconsistencies, inappropriate key treatment decisions, or significant cross-step contradictions that cannot be resolved through localized corrections.
\end{itemize}

\paragraph{2. Revision recommendations.}
\textbf{Are revisions recommended?}\quad $\square$ No\quad $\square$ Yes

If yes, please specify:
\begin{center}
\small
\setlength{\tabcolsep}{4pt}
\renewcommand{\arraystretch}{1.1}
\begin{tabular}{@{}p{\dimexpr0.22\linewidth-2\tabcolsep\relax}p{\dimexpr0.34\linewidth-2\tabcolsep\relax}p{0.44\linewidth}@{}}
\toprule
Step / Action ID & Identified Issue & Recommended Revision \\
\midrule
\rule{0pt}{2.0ex} & & \\
\rule{0pt}{2.0ex} & & \\
\rule{0pt}{2.0ex} & & \\
\bottomrule
\end{tabular}
\end{center}

\paragraph{3. Cross-step consistency.}
\textbf{Do any identified issues affect subsequent clinical decisions?}\quad $\square$ No\quad $\square$ Yes

If yes, specify the affected steps and required corrections:

\noindent\rule{\linewidth}{0.4pt}

\section{Clinical Expert Review and Quality Control of PLAN Training Data}
\label{app:plan_training_expert_review}

\paragraph{Overview.}
As described in Appendix~A, the Guideline Planner is trained using four guideline-derived tasks: AE, RETRIEVE, CONTINUE, and PLAN. The first three tasks are constructed through predefined rules, whereas PLAN employs GPT-5.6-sol to generate synthetic patient states and corresponding guideline-grounded clinical plans. We therefore focus clinical expert review on PLAN training data, where LLM-generated clinical decisions require additional validation for guideline consistency, clinical appropriateness, and patient safety.

\paragraph{PLAN data quality control.}
Each generated PLAN example contains a synthetic patient state, one or more accepted clinical plans, and supporting guideline references. The quality-control process examines whether the generated content follows the required data schema, whether cited guideline references and source quotations are valid, and whether the proposed actions are consistent with the available patient-state information.

Particular attention is given to the treatment of missing or uncertain clinical evidence, the satisfaction of treatment prerequisites, and the distinction between completed examinations and newly required actions. Controlled state pairs are also examined to determine whether clinically meaningful changes in patient states lead to appropriate changes in planning decisions.

\paragraph{Clinical expert review.}
Clinical review of synthetic PLAN data involves two medical experts. Reviewers are provided with the synthetic patient states, generated planning targets, corresponding guideline passages, and supporting source references. The review focuses on five aspects:

\begin{enumerate}[leftmargin=*, itemsep=3pt]
    \item \textbf{Guideline consistency.}
    Whether clinical recommendations are supported by the designated guideline version, including relevant indications, contraindications, and eligibility criteria.

    \item \textbf{Patient-state consistency.}
    Whether synthetic clinical findings are internally coherent and whether unknown or pending information is appropriately distinguished from confirmed evidence.

    \item \textbf{Clinical decision validity.}
    Whether the proposed diagnostic examinations, treatment recommendations, and follow-up actions are appropriate for the stated patient condition.

    \item \textbf{Decision prerequisites and safety.}
    Whether required clinical prerequisites are satisfied or explicitly stated, and whether premature, contraindicated, or otherwise unsafe actions are avoided.

    \item \textbf{Decision sensitivity and guideline grounding.}
    Whether changes in decision-relevant patient variables lead to appropriate planning changes and whether recommendations can be traced to the supporting guideline passages.
\end{enumerate}

\paragraph{Review outcomes.}
Following clinical assessment, PLAN training examples are classified into two categories:

\begin{enumerate}[leftmargin=*, itemsep=3pt]
    \item \textbf{Acceptable:}
    The synthetic patient state and generated clinical plan are internally consistent, clinically reasonable, and supported by the designated guidelines. Clinical recommendations appropriately account for available evidence, treatment indications, contraindications, and necessary decision prerequisites. No major clinical errors or unsupported recommendations are identified. Localized corrections or refinements may be recommended.

    \item \textbf{Fail:}
    The example contains substantial clinical errors, major guideline inconsistencies, unsupported treatment recommendations, incorrect decision prerequisites, or contradictory patient-state information that cannot be adequately resolved through localized corrections. Such examples are not considered suitable for clinical planning supervision.
\end{enumerate}

Only examples meeting the clinical quality requirements are considered acceptable. Identified issues and recommended corrections are documented to support quality control and reproducibility.

\subsection{Clinical Expert Review Form for PLAN Training Data}
\label{app:plan_training_review_form}

\noindent\textbf{Example ID:}
\rule{0.17\linewidth}{0.4pt}\hfill
\textbf{Reviewer ID:}
\rule{0.17\linewidth}{0.4pt}

\noindent\textbf{Cancer Type:}
$\square$ LUAD\quad
$\square$ UCEC\quad
$\square$ NPC

\noindent\textbf{Guideline Version:}
\rule{0.43\linewidth}{0.4pt}

\paragraph{1. Overall assessment.}
Please evaluate the synthetic patient state and generated clinical plan against the corresponding guideline passages and source references.

\begin{itemize}[leftmargin=*, itemsep=3pt]
    \item[$\square$] \textbf{Acceptable.}
    The generated example is clinically reasonable, internally consistent, and guideline-supported. Clinical actions appropriately account for available evidence and necessary decision prerequisites. No major clinical errors or unsafe recommendations are identified. Localized corrections may be recommended.

    \item[$\square$] \textbf{Fail.}
    The example contains major clinical errors, unsupported recommendations, incorrect treatment prerequisites, or substantial guideline inconsistencies that cannot be resolved through localized corrections.
\end{itemize}

\paragraph{2. Revision recommendations.}
\textbf{Are revisions recommended?}
\quad $\square$ No\quad $\square$ Yes

If yes, please specify:

\begin{center}
\small
\setlength{\tabcolsep}{4pt}
\renewcommand{\arraystretch}{1.1}
\begin{tabular}{@{}p{0.23\linewidth}p{0.32\linewidth}p{0.37\linewidth}@{}}
\toprule
State / Action ID & Identified Issue & Recommended Revision \\
\midrule
\rule{0pt}{2.0ex} & & \\
\rule{0pt}{2.0ex} & & \\
\rule{0pt}{2.0ex} & & \\
\bottomrule
\end{tabular}
\end{center}

\paragraph{3. Guideline consistency.}
\textbf{Are all clinical recommendations supported by the designated guideline passages?}
\quad $\square$ Yes\quad $\square$ No

If no, specify the unsupported recommendations and corresponding guideline references:

\noindent\rule{\linewidth}{0.4pt}

\end{document}

%% file: math_commands.tex
\usepackage{amsmath,amsfonts,bm}

\def\eqref#1{equation~\ref{#1}}

\def\1{\bm{1}}

\DeclareMathAlphabet{\mathsfit}{\encodingdefault}{\sfdefault}{m}{sl}
\SetMathAlphabet{\mathsfit}{bold}{\encodingdefault}{\sfdefault}{bx}{n}

